%% file: main.tex
\pdfoutput=1
\documentclass[10pt,twocolumn,letterpaper]{article}
\usepackage[pagenumbers]{cvpr}
\usepackage{booktabs}
\usepackage{placeins}
\usepackage{array,makecell}
\usepackage{algorithm}
\usepackage[noend]{algpseudocode}
\newcolumntype{N}{>{\centering\arraybackslash}p{0.80cm}}
\newcommand{\method}{ACG}
\usepackage{enumitem}
\usepackage{graphicx}
\newcommand{\panel}[1]{(#1)}
\usepackage{adjustbox}
\usepackage{amsmath,amssymb}
\usepackage{amsthm}
\newtheorem{proposition}{Proposition}
\definecolor{cvprblue}{rgb}{0.21,0.49,0.74}
\usepackage[pagebackref,breaklinks,colorlinks,allcolors=cvprblue]{hyperref}

\AtBeginDocument{\crefname{table}{Table}{Tables}\crefname{section}{Section}{Sections}\crefname{figure}{Figure}{Figures}\crefname{equation}{Eq.}{Eqs.}}
\title{\input{sec/title}}
\author{Yihe Tian\textsuperscript{1*} \quad Zhengbo Zhang\textsuperscript{2*} \quad Kwan Man Cheng\textsuperscript{3} \quad Bing Xu\textsuperscript{1\dag}\\
{\normalsize \textsuperscript{1}Tsinghua University \quad \textsuperscript{2}Institute of Automation, Chinese Academy of Sciences \quad \textsuperscript{3}Carnegie Mellon University}\\
{\tt\scriptsize tianyh25@mails.tsinghua.edu.cn \quad zhangzhengbo2025@ia.ac.cn \quad ncheng2@andrew.cmu.edu \quad bingxu@tsinghua.edu.cn}\\[-3pt]
{\footnotesize \textsuperscript{*}Equal contribution \quad \textsuperscript{\dag}Corresponding author}}

\begin{document}
\twocolumn[{\renewcommand\twocolumn[1][]{#1}\maketitle\vspace{-12pt}{\centering
\includegraphics[width=\textwidth]{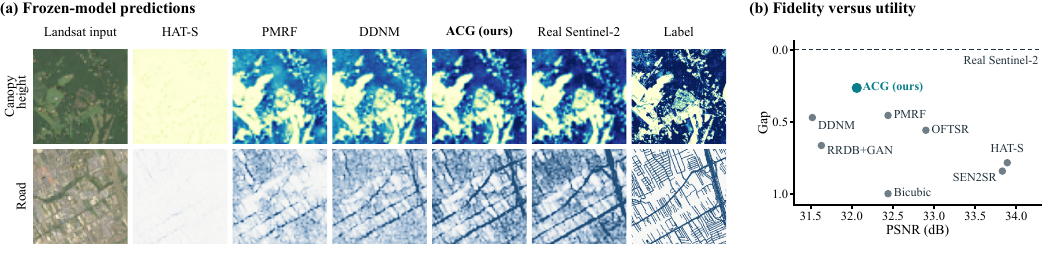}
\captionof{figure}{Reusing frozen Sentinel-2 models on Landsat. \panel{a} Frozen-model predictions. \panel{b} Fidelity versus utility.}\label{fig:teaser}
\par}\vspace{2pt}}]
\input{sec/abstract}
\input{sec/body}

\FloatBarrier
{
    \small
    \bibliographystyle{ieeenat_fullname}
    \bibliography{main}
}
\input{sec/supp}

\end{document}

%% file: sec/title.tex
Anchor-Constrained Generation for Reusing Sentinel-2 Models on Landsat

%% file: sec/abstract.tex
\begin{abstract}
Reusing 10\,m Sentinel-2 models on the longer 30\,m Landsat record requires translating Landsat inputs into images that frozen models can read without retraining. Existing super-resolution (SR) methods either lack fine detail, alter coarse content or assume a 30\,m measurement of the target image, which does not exist across sensors. We propose anchor-constrained generation (ACG), which fixes the 30\,m view of every output to a regression anchor and generates only the missing detail. A rectified flow trained in the null space of the degradation operator supplies this detail without altering the anchor. ACG is trained without task labels or downstream supervision, so one generator serves all frozen models. We build a global benchmark that evaluates SR outputs with 15 frozen Sentinel-2 models across five tasks and three architectures. ACG improves all three regression backbones that we test. It beats every existing method on 14 of the 15 benchmark models and on all four public models released by others. In contrast, the output with the highest PSNR is among the least useful inputs for the frozen models. Furthermore, projecting an unconstrained generator onto the anchor after sampling does not recover the gains of constrained training. This projection gap shows that the constraint has to be imposed during training. {\urlstyle{same}\Urlmuskip=0mu\def\UrlBreaks{\do\/}\expandafter\def\csname do@url@hyp\endcsname{}The benchmark is available at \href{https://huggingface.co/datasets/blossomiao/ACG-Landsat-Sentinel2-Benchmark}{\nolinkurl{huggingface.co/datasets/blossomiao/ACG-Landsat-Sentinel2-Benchmark}}.}
\end{abstract}

%% file: sec/body.tex
\section{Introduction}

A model trained on the images of one sensor cannot read those of another, and retraining it requires labels that released models rarely come with. We study this cross-sensor reuse on Landsat and Sentinel-2. Earth observation models trained on 10\,m Sentinel-2 imagery, available only since 2015, are applied to landcover mapping~\cite{Brown2022DynamicWorld}, canopy height estimation~\cite{Lang2023CanopyHeight} and surface water mapping~\cite{Wright2025OmniWaterMask}. Reusing these models on the longer 30\,m Landsat record would extend them to earlier years and to a second operating sensor~\cite{MultiSensor,Pham2026UrbanSR}. A super-resolution (SR) model enables this reuse by converting each Landsat patch into a \mbox{Sentinel-2}~like image, so that every frozen model can read it without retraining. This conversion bridges a $3\times$ resolution gap and radiometric differences~\cite{NEW_Claverie2018HLS,NEW_Zhang2018S2L8}. The SR model sees none of the losses, features or labels of the frozen models, so it also serves models released by others.

Regression SR predicts the 30\,m view of the Sentinel-2 image well, but its detail is too weak for the frozen models. Figure~\ref{fig:teaser}(a) shows that a frozen model finds almost no canopy or roads on the output of a Hybrid Attention Transformer (HAT-S)~\cite{HAT}. Generative SR adds detail, but existing methods either leave the 30\,m view unconstrained~\cite{NEW_Saharia2022SR3,NEW_Yue2023ResShift,PMRF2025} or tie it to a measured low-resolution image~\cite{NEW_Kawar2022DDRM,NEW_Chung2023DPS,DDNM2023}. The first group can alter coarse content that regression already predicts well. The second group assumes that the 30\,m view is measured, but across sensors it can only be predicted.

We propose anchor-constrained generation (\method). The anchor is the calibrated 30\,m view of a regression output. A conditional rectified flow is trained within the null space of a fixed degradation operator, so it adds only detail that leaves the anchor unchanged. In Figure~\ref{fig:teaser}(a), the predictions of the frozen model on the \method\ input resemble those on real Sentinel-2. Figure~\ref{fig:teaser}(b) plots PSNR against the utility gap, which measures how far the scores of the frozen models remain from those on real Sentinel-2. HAT-S has the highest PSNR and one of the largest gaps, while \method\ leaves the smallest gap at a lower PSNR. Higher fidelity therefore does not ensure a more useful input. On our benchmark, \method\ improves all three regression backbones, HAT, SEN2SR and ESC. \method\ beats every existing method on 14 of the 15 frozen models. It also gives the best inputs for four public models.

The constraint can also be imposed after sampling, by projecting the outputs of any generator onto the anchor. We therefore ask whether constrained training is needed. For exact generators, both routes would give identical output distributions, and constrained training would be unnecessary. However, for trained generators with the same anchor, network and training budget, the two routes differ. Projection restores the 30\,m view but leaves the detail unchanged, whereas training within the constraint gives more useful inputs to the frozen models. We call this difference the projection gap. Detail power, the spectral power of the detail, explains part of it. The constrained generator's detail has nearly the power of real Sentinel-2 detail while the projected generator's stays below it, but at equal detail power most of the advantage remains. Our contributions are:
\begin{enumerate}[leftmargin=*,itemsep=1pt,topsep=2pt]
\item \textbf{A benchmark for cross-sensor model reuse.} We build the first global benchmark that scores cross-sensor inputs with frozen target-sensor models. It covers five tasks with high-resolution labels and three architectures on real Landsat--Sentinel-2 pairs.
\item \textbf{Anchor-constrained generation.} We propose a task-agnostic SR model that fixes the 30\,m view of every sample to a regression anchor and generates only null-space detail. Trained without downstream supervision, one generator serves all frozen models, including models released by others. On our benchmark, an \method\ model gives the best mean score on all five tasks. It also gives the best inputs for four public models.
\item \textbf{The projection gap.} We show that, under the same anchor, network and training budget, training within the constraint serves frozen models better than projection after sampling, and that detail power explains part of it.
\end{enumerate}
\noindent Code, patch lists and frozen checkpoints will be released.

\section{Related Work}

\paragraph{Restoration as an interface to task models.}
Image restoration can serve downstream recognition through joint training or only at evaluation. Following early studies on SR for recognition~\cite{NEW_Dai2016SRHelpful,NEW_Haris2021TaskDrivenSR}, SR4IR~\cite{SR4IR}, UniRestore~\cite{UniRestore} and EDTR~\cite{Kim2025EDTR} couple restoration to task networks through task losses, prompts or task features, whereas VRD-IR~\cite{RecognitionIR} learns a shared enhancement model without task annotations. SeeSR~\cite{SeeSR} and TexADiff~\cite{TexADiff} evaluate generative SR~\cite{NEW_Wang2024StableSR,NEW_Yu2024SUPIR} with pretrained detectors. In remote sensing, cross-sensor reuse typically bypasses pixel restoration. AnySat~\cite{AnySat} and OlmoEarth~\cite{OlmoEarth} align sensors in feature space, and adapters and feature upsamplers~\cite{GeoAdapt,SegEarthOV} change the feature path of a frozen network. Most of these approaches require access to the losses, features or architecture of each task network. In contrast, \method\ changes only the input pixels of frozen models and uses no task losses.

\paragraph{Consistency and conditional generation.}
Generative SR methods that keep the output consistent with a low-resolution input differ in where the coarse content comes from and when consistency is imposed. With a measured low-resolution image, consistency is enforced by a final projection layer~\cite{ExplorableSR}, by guidance with a known forward operator~\cite{NEW_Kawar2022DDRM,NEW_Chung2023DPS} or by range--null-space decomposition~\cite{NEW_Schwab2019NullSpace,Chen2020DeepDecomposition,Wang2023GANNullSpace}. Among the null-space methods, DDNM~\cite{DDNM2023} replaces the range part of an unconditional prior with the measurement at every step, GSNR~\cite{GSNR} represents the null-space component on the smoothest graph modes and NullFlow~\cite{NullFlow2026} confines a one-step flow to the measurement-consistent set. Without an exact measurement, Wan \etal~\cite{Wan2023DebiasCoarsely} debias a coarse field and use it to constrain an unconditional prior at sampling time. PMRF~\cite{PMRF2025} addresses the perception--distortion trade-off~\cite{NEW_Blau2018PD,NEW_Freirich2021DPWasserstein} by transporting noisy posterior-mean predictions toward the sharp image distribution with a rectified flow~\cite{RectifiedFlow2023,NEW_Lipman2023FlowMatching} in full image space. The constrained methods therefore rely on a measurement or on sampling-time guidance, whereas PMRF predicts the coarse content without fixing it. In contrast, \method\ fixes the 30\,m view to the prediction of a cross-sensor regression network and trains a conditional flow within the null space of the degradation operator.

\begin{figure*}[t]
\centering
\includegraphics[width=\textwidth]{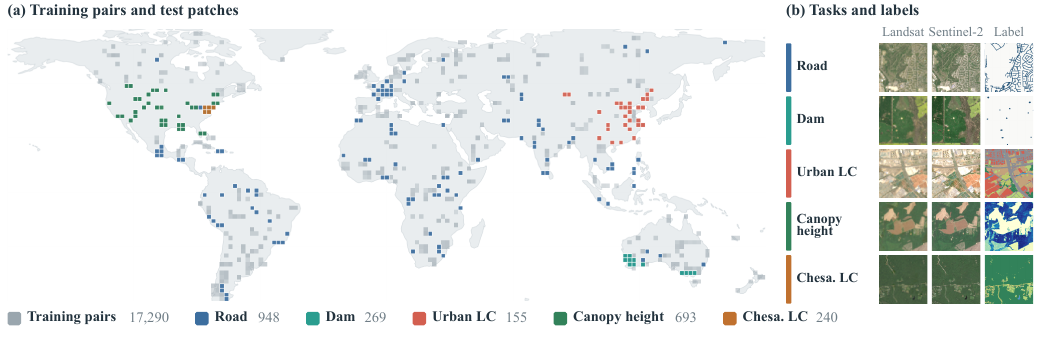}
\caption{The benchmark. \panel{a} SR training pairs and the test patches of the five tasks, with counts. \panel{b} One window per task, shown as Landsat, paired Sentinel-2 and reference label.}\label{fig:1}
\end{figure*}

\section{Benchmark for Cross-Sensor Model Reuse}\label{sec:bench}

Task benchmarks such as Open-Canopy~\cite{OpenCanopy}, SpaceNet~\cite{SpaceNet}, the Global-Scale road dataset~\cite{GlobalRoadGraph} and RWDS~\cite{SatelliteShift} evaluate task models, whereas SR and pansharpening datasets such as DSen2~\cite{NEW_Lanaras2018DSen2}, WorldStrat~\cite{NEW_Cornebise2022WorldStrat}, Land2Sent~\cite{Wang2026Land2Sent} and PanScale~\cite{PanScale} evaluate reconstruction. GeoSR-Bench~\cite{Li2026GeoSRBench} adds downstream tasks but fine-tunes the task models on the output of each SR model. In contrast, our benchmark keeps trained target-sensor models frozen and scores the input that another sensor provides, which separates input quality from model adaptation. Table~\ref{tab:1} compares our benchmark with three of them.

\paragraph{Evaluation protocol.}
Given a 30\,m Landsat patch $y$, a candidate SR model $F$ and a bank of frozen 10\,m Sentinel-2 models $\{f_j\}$, we score how well $f_j(F(y))$ recovers the task labels. During training, $F$ may use paired cross-sensor images but neither the frozen models nor task labels, and at test time it receives only $y$. Passing the paired Sentinel-2 image through the same models gives the target-sensor reference. A benchmark result is specified by the test patch list, the number of SR samples read per patch and the frozen model checkpoints with fixed normalization, validity masks and decision rules.

\begin{table}[t]
\centering
\caption{SR benchmarks. Frozen models are trained on the target sensor and kept fixed, and public models are released by others.}\label{tab:1}
\small
\setlength{\tabcolsep}{3pt}\renewcommand{\arraystretch}{0.9}
\resizebox{\linewidth}{!}{\begin{tabular}{lccccc}
\toprule
Benchmark & \makecell{Cross-\\sensor} & \makecell{Landsat\\$\to$ Sentinel-2} & \makecell{Task\\labels} & \makecell{Frozen\\models} & \makecell{Public\\models} \\
\midrule
WorldStrat~\cite{NEW_Cornebise2022WorldStrat} & \checkmark & -- & -- & -- & -- \\
Land2Sent~\cite{Wang2026Land2Sent} & \checkmark & \checkmark & -- & -- & -- \\
GeoSR-Bench~\cite{Li2026GeoSRBench} & \checkmark & -- & \checkmark & -- & -- \\
\textbf{Ours} & \checkmark & \checkmark & \checkmark & \checkmark & \checkmark \\
\bottomrule
\end{tabular}}
\end{table}

\paragraph{Data and labels.}
Figure~\ref{fig:1} shows the data of the five tasks, namely Road, Dam, Urban landcover (Urban LC), Canopy height and Chesapeake landcover (Chesa.\ LC). Each test patch pairs a $192\times192$ Landsat 8/9 image at 30\,m with the $576\times576$ Sentinel-2 image at 10\,m of the same 5.76\,km square. The SR model reads the blue, green, red and near-infrared (NIR) bands of Landsat and predicts the same bands of Sentinel-2. All images are cloud-masked Level-2 surface reflectance. The two acquisitions of a pair are at most 24 hours apart and within one hour for 90\% of the acquisition pairs. A sub-pixel shift estimated per pair is removed when the estimate is reliable. SR models are trained without task labels on 17,290 separate pairs, none of which shares a Landsat--Sentinel-2 acquisition pair with a test patch. Labels from vector maps and 0.5--1\,m sources, listed in the supplementary material, are aligned to the 10\,m grid, and pixels below 95\% valid coverage are masked.

\paragraph{Models and metrics.}
For every task we train SegFormer-B5~\cite{SegFormer2021}, a ConvNeXt V2~\cite{ConvNeXtV22023} U-Net and Swin-T~\cite{Swin2021} with UPerNet~\cite{UPerNet2018} on real Sentinel-2 patches from the task's training split, and then freeze them, which gives 15 frozen models. We also evaluate four publicly released Sentinel-2 models with their released weights and input scaling, namely the canopy height model of Lang \etal~\cite{Lang2023CanopyHeight}, the Fields of The World (FTW) model~\cite{Kerner2025FTW}, the RGB Delineate Anything (DA) model~\cite{Lavreniuk2025DelineateAnything} and the OmniWaterMask (OWM) water model~\cite{Wright2025OmniWaterMask}. Road is scored by average precision (AP), Dam by F1, Urban LC and Chesa.\ LC by mean intersection over union (mIoU), and Canopy height by root-mean-square error (RMSE).

\section{Anchor-Constrained Generation}\label{sec:method}

\begin{figure*}[t]
\centering
\includegraphics[width=\textwidth]{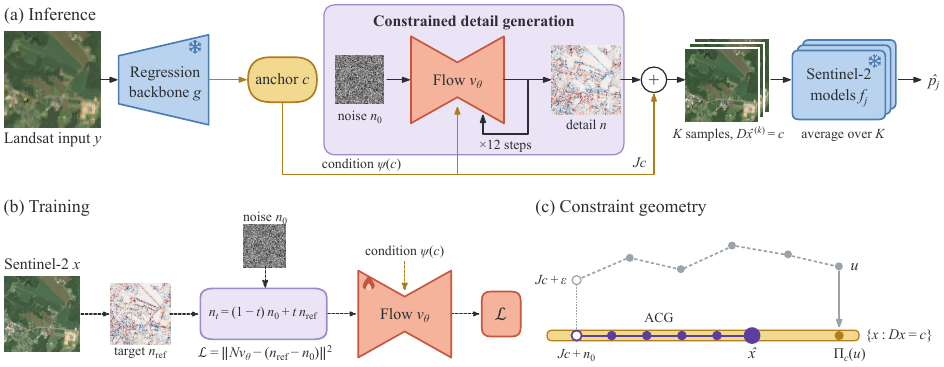}
\caption{Overview of \method. \panel{a} Inference. \panel{b} Training. \panel{c} Constraint geometry.}\label{fig:2}
\end{figure*}

Figure~\ref{fig:2} gives an overview of \method. At inference, \method\ takes the calibrated 30\,m view of a regression output as the anchor, and a rectified flow adds null-space detail that preserves this view. During training, \method\ fits the flow to the null-space detail of real Sentinel-2 images given the anchor.

\subsection{Coarse part and detail}\label{sec:ops}

We first split an image into the part that its 30\,m view determines and the detail that this view cannot show. Let $y$ be the Landsat input and $x$ the paired Sentinel-2 image on the 10\,m grid. We fix a nominal linear operator $D$ that maps the 10\,m grid to the 30\,m grid and call $Dx$ the 30\,m view of $x$. The operator $D$ is a Gaussian blur with $\sigma=1.5$ pixels followed by $3\times$ subsampling at the center of each $3\times3$ block. Its minimum-norm right inverse $J=D^\top(DD^\top)^{-1}$ satisfies $DJ=I$. The operators $JD$ and $N=I-JD$ are complementary orthogonal projectors on the 10\,m grid, and $N$ projects onto the null space $\ker D$ of $D$. Every image therefore splits uniquely into a coarse part $JDx$, which is its 30\,m view lifted back to the 10\,m grid, and a detail $Nx$,
\begin{equation}
x=JDx+Nx,\qquad JDx\perp Nx .
\label{eq:split}
\end{equation}
As a result, for any SR model whose output takes the form $\widehat x=Jc+n$, with a 30\,m view $c$ and a detail $n$ that satisfies $Dn=0$, the error separates into two orthogonal terms,
\begin{equation}
\|\widehat x-x\|^2=\|J(c-Dx)\|^2+\|n-Nx\|^2 .
\label{eq:errsplit}
\end{equation}
The first term depends only on the 30\,m view $c$, and the second only on the detail $n$. A minimum mean squared error predictor stays close to zero at high frequencies~\cite{NEW_Blau2018PD,NEW_Freirich2021DPWasserstein}, so usable detail has to be sampled. For the 30\,m view, consider an estimator $\widehat x$ that depends on $x$ only through $y$ and whose detail $N\widehat x$ is distributed as $p(Nx\mid y)$. Its expected error is
\[
\mathbb E\|\widehat x-x\|^2=\mathbb E\big\|J\big(D\widehat x-\mathbb E[Dx\mid y]\big)\big\|^2+V_C+2V_N ,
\]
where $V_C$ and $V_N$ are the expected posterior variances of the coarse part $JDx$ and of the detail $Nx$. Neither variance depends on the estimator, so the error is smallest when the 30\,m view is the conditional mean $\mathbb E[Dx\mid y]$. The supplementary material gives the proof. Accordingly, \method\ adopts $\widehat x=Jc+n$, with a regression anchor in place of $\mathbb E[Dx\mid y]$ and a generator for $n$ only.

\subsection{Regression anchor}

A regression backbone $g$ trained on paired data maps $y$ to a 10\,m Sentinel-2 estimate. The anchor is the calibrated 30\,m view of this estimate, the part that regression predicts well,
\begin{equation}
c(y)=\mathcal C_g\big(Dg(y)\big),
\label{eq:anchor}
\end{equation}
where the calibration $\mathcal C_g$ applies one fixed gain per band and radial frequency. It is fitted on held-out pairs to remove the linear bias of $Dg(y)$ against $Dx$, as the supplementary material describes. Null-space methods for restoration constrain the output to a measured low-resolution image~\cite{DDNM2023}, which exists when the input is a degraded copy of the target. However, across sensors the Landsat image is not $Dx$, so no such measurement exists. The anchor therefore replaces the measurement with a prediction of $Dx$, which makes a null-space constraint available. Because $g$ outputs a target-domain prediction, the anchor also absorbs the radiometric and spectral differences between the sensors. Furthermore, any regression SR network can serve as $g$, and we use HAT-S~\cite{HAT}, SEN2SR~\cite{SEN2SR2026} and ESC~\cite{ESC2025} in turn.

\subsection{Constrained detail generation}

Rectified flow~\cite{RectifiedFlow2023} and flow matching~\cite{NEW_Lipman2023FlowMatching} connect source and target samples by straight paths. A velocity network $v_\theta$ regresses the displacement from source to target under squared error, and sampling then integrates this velocity from the source distribution with a few Euler steps. Within this framework, \method\ restricts the source samples, the targets and the velocity to $\ker D$, as Algorithm~\ref{alg:acg} summarizes.

The anchor already determines the 30\,m view of the output, so the generator only has to supply the detail and no sample can change this view. Each sample takes the form
\begin{equation}
\widehat x=Jc+n,\qquad Dn=0,
\label{eq:1}
\end{equation}
so $D\widehat x=c$ for every sample. Let $s$ be the per-band root-mean-square of $Nx$ over the training data. Dividing by $s$ gives the four bands the same target scale. Both the normalized target $n_{\rm ref}=Nx/s$ and the initial noise $n_0=N\epsilon$, with $\epsilon\sim\mathcal N(0,I)$, lie in the null space, as does every point along the linear path $n_t=(1-t)n_0+tn_{\rm ref}$. Accordingly, a velocity network is trained with the projected rectified-flow objective~\cite{RectifiedFlow2023}
\begin{equation}
\mathcal L=\mathbb E_{t,\epsilon,(y,x)}\,\big\|Nv_\theta(n_t,t,\psi(c))-(n_{\rm ref}-n_0)\big\|^2,
\label{eq:6}
\end{equation}
where $t\in[0,1]$ is drawn from a logit-normal distribution, $\theta$ are the network weights and the anchor context $\psi(c)=10Jc$ scales reflectance to the unit scale of $n_t$. At inference, a noise draw $n_0$ is integrated from $t=0$ to $1$ along $\dot n_t=Nv_\theta(n_t,t,\psi(c))$ with 12 Euler steps, and the endpoint is rescaled by $s$ to give the detail $n=s\,n_1$. Because $n_0$ and the projected velocity lie in $\ker D$, every Euler step stays in $\ker D$, so $Dn=0$ holds for any number of steps.

\paragraph{Network.} The anchor enters both as the shared coarse output $Jc$ and as the context $\psi(c)$, which is concatenated with $n_t$ at the input of the velocity network. The network is a pixel-space U-Net on the 10\,m grid, where $N$ and $J$ act directly without a learned decoder. We train the network from scratch for 120k iterations. The supplementary material lists its architecture and training settings.

\paragraph{Readout.} Independent noise draws give $K$ samples $\widehat x^{(1)},\dots,\widehat x^{(K)}$. Each frozen model $f_j$ reads all of them, and the predictions are averaged as $\widehat p_j=\frac1K\sum_k f_j(\widehat x^{(k)})$. Because the frozen models are nonlinear, averaging predictions differs from reading the mean sample, and the mean sample loses detail that varies across samples.

\begin{algorithm}[t]
\caption{\method\ training and inference}\label{alg:acg}
\small
\begin{algorithmic}[1]
\Require paired patches $(y,x)$; regression backbone $g$; calibration $\mathcal C_g$; frozen models $\{f_j\}$
\State $c(y)\gets\mathcal C_g(Dg(y))$ for every Landsat patch $y$ \Comment{anchor}
\Repeat \Comment{learn detail within the constraint}
  \State sample $(y,x)$, $\epsilon\sim\mathcal N(0,I)$, $t\sim$ logit-normal
  \State $n_{\rm ref}\gets Nx/s$;\; $n_0\gets N\epsilon$;\; $n_t\gets(1-t)n_0+t\,n_{\rm ref}$
  \State gradient step on $\|Nv_\theta(n_t,t,\psi(c(y)))-(n_{\rm ref}-n_0)\|^2$
\Until{120k iterations}
\Function{Infer}{$y$}
  \State $c\gets c(y)$
  \For{$k=1,\dots,K$}
    \State integrate $\dot n_t=Nv_\theta(n_t,t,\psi(c))$ from $n_0^{(k)}=N\epsilon^{(k)}$ in 12 steps
    \State $\widehat x^{(k)}\gets Jc+s\,n_1^{(k)}$ \Comment{$D\widehat x^{(k)}=c$}
  \EndFor
  \State \Return $\widehat p_j=\frac1K\sum_k f_j(\widehat x^{(k)})$ for every frozen model $j$
\EndFunction
\end{algorithmic}
\end{algorithm}

\begin{table*}[t]
\centering
\caption{Frozen Sentinel-2 models on Landsat-derived inputs. B5, U and S denote SegFormer-B5, U-Net and Swin-T. Bold: best method.}\label{tab:2}
\footnotesize
\setlength{\tabcolsep}{2.4pt}\renewcommand{\arraystretch}{0.92}
\begin{tabular}{@{}l*{15}{N}@{}}
\toprule
 & \multicolumn{3}{c}{\makecell{Road\\AP $\uparrow$}} & \multicolumn{3}{c}{\makecell{Dam\\F1 $\uparrow$}} & \multicolumn{3}{c}{\makecell{Urban LC\\mIoU $\uparrow$}} & \multicolumn{3}{c}{\makecell{Canopy height\\RMSE (m) $\downarrow$}} & \multicolumn{3}{c}{\makecell{Chesa. LC\\mIoU $\uparrow$}} \\
\cmidrule(lr){2-4}\cmidrule(lr){5-7}\cmidrule(lr){8-10}\cmidrule(lr){11-13}\cmidrule(lr){14-16}
Method & B5 & U & S & B5 & U & S & B5 & U & S & B5 & U & S & B5 & U & S \\
\midrule
Real Sentinel-2 & 0.419 & 0.543 & 0.453 & 0.558 & 0.519 & 0.706 & 0.438 & 0.444 & 0.448 & 3.87 & 3.81 & 4.15 & 0.487 & 0.478 & 0.492 \\
\midrule
Bicubic & 0.044 & 0.042 & 0.042 & 0.368 & 0.261 & 0.454 & 0.258 & 0.201 & 0.204 & 8.90 & 8.98 & 8.96 & 0.370 & 0.245 & 0.280 \\
Deep-Harm.~\cite{DeepHarmonization2024} & 0.044 & 0.042 & 0.043 & 0.313 & 0.182 & 0.450 & 0.274 & 0.232 & 0.257 & 8.87 & 9.00 & 8.95 & 0.385 & 0.289 & 0.324 \\
TTST~\cite{TTST2024} & 0.062 & 0.053 & 0.051 & 0.347 & 0.257 & 0.477 & 0.276 & 0.239 & 0.264 & 8.88 & 8.99 & 8.95 & 0.399 & 0.257 & 0.294 \\
RRDB+GAN~\cite{Michel2024} & 0.184 & 0.131 & 0.149 & 0.395 & 0.331 & 0.611 & 0.264 & 0.234 & 0.246 & 5.91 & 6.79 & 6.68 & 0.404 & 0.366 & 0.392 \\
OFTSR~\cite{OFTSR2026} & 0.197 & 0.191 & 0.158 & \textbf{0.494} & 0.363 & 0.635 & 0.313 & 0.298 & 0.296 & 7.10 & 7.40 & 7.18 & 0.431 & 0.393 & 0.401 \\
DDNM~\cite{DDNM2023} & 0.295 & 0.301 & 0.285 & 0.389 & 0.354 & 0.446 & 0.326 & 0.317 & 0.325 & 4.71 & 5.36 & 5.47 & 0.440 & 0.423 & 0.437 \\
PMRF~\cite{PMRF2025} & 0.257 & 0.263 & 0.249 & 0.424 & 0.359 & 0.624 & 0.347 & 0.338 & 0.345 & 6.10 & 6.30 & 6.37 & 0.440 & 0.418 & 0.428 \\
\midrule
HAT-S~\cite{HAT} & 0.076 & 0.073 & 0.063 & 0.469 & 0.324 & 0.595 & 0.298 & 0.263 & 0.282 & 8.88 & 8.99 & 8.95 & 0.414 & 0.306 & 0.334 \\
SEN2SR~\cite{SEN2SR2026} & 0.074 & 0.075 & 0.064 & 0.411 & 0.315 & 0.541 & 0.293 & 0.258 & 0.280 & 8.87 & 8.99 & 8.94 & 0.390 & 0.305 & 0.321 \\
ESC~\cite{ESC2025} & 0.055 & 0.046 & 0.047 & 0.396 & 0.295 & 0.558 & 0.302 & 0.262 & 0.286 & 8.89 & 8.99 & 8.95 & 0.414 & 0.303 & 0.346 \\
\midrule
HAT + \method & \textbf{0.329} & \textbf{0.345} & \textbf{0.340} & 0.458 & \textbf{0.406} & \textbf{0.648} & 0.372 & \textbf{0.366} & \textbf{0.375} & 4.44 & 4.63 & 4.81 & \textbf{0.462} & \textbf{0.445} & \textbf{0.465} \\
SEN2SR + \method & 0.325 & 0.341 & 0.332 & 0.355 & 0.382 & 0.590 & 0.367 & 0.359 & 0.365 & \textbf{4.25} & \textbf{4.37} & \textbf{4.32} & 0.454 & 0.443 & 0.455 \\
ESC + \method & 0.320 & 0.332 & 0.325 & 0.388 & 0.391 & 0.644 & \textbf{0.374} & \textbf{0.366} & 0.371 & 4.37 & 4.52 & 4.59 & 0.455 & 0.442 & 0.456 \\
\bottomrule
\end{tabular}
\end{table*}

\subsection{Projection after sampling}\label{sec:proj}

We also test a second route that imposes the constraint after sampling. Here an unconstrained generator produces a sample $u$, which is projected onto the set $\{x:Dx=c\}$ of images whose 30\,m view is $c$,
\begin{equation}
\Pi_c(u)=u+J(c-Du)=Jc+Nu.
\end{equation}
Figure~\ref{fig:2}(c) illustrates both routes. In this comparison, the unconstrained generator retains the anchor, conditioning, network, scaling and training budget of \method. It learns the full residual $u_{\rm ref}=(x-Jc)/s$ from unprojected noise $\epsilon$ and outputs $u=Jc+s\,u_1$ at its flow endpoint $u_1$.

The projection $\Pi_c$ discards only the coarse part of $u$. Therefore, if the unconstrained generator samples $u$ exactly from $p(x\mid c)$ and the constrained generator samples $n$ exactly from $p(Nx\mid c)$, then, given $c$, $\Pi_c(u)=Jc+Nu$ and $Jc+n$ are both distributed as $Jc+Nx$. Both routes use the same information, so any measured difference between them stems from what a finite model learns under a fixed budget and from the finite-step sampling of its flow.

We compare the objectives of the two routes term by term. The unconstrained target splits as $u_{\rm ref}=n_{\rm ref}+r$, where $r=JDu_{\rm ref}=J(Dx-c)/s$ is the anchor residual. Let $v=v_\theta(u_t,t,\psi(c))$ be the unconstrained velocity at the state $u_t=(1-t)\epsilon+tu_{\rm ref}$. Since $JD$ and $N$ are complementary orthogonal projectors, the flow-matching error of this route has two orthogonal terms,
\begin{equation}
\begin{aligned}
\|v-(u_{\rm ref}-\epsilon)\|^2={}&\|Nv-(n_{\rm ref}-N\epsilon)\|^2\\
&+\|JDv-(r-JD\epsilon)\|^2 .
\end{aligned}
\label{eq:prop}
\end{equation}
The first term has the target of Eq.~(\ref{eq:6}), whereas the second requires the generator to predict the anchor residual $r$ that projection discards. As the supplementary material reports, this second term makes up 24\% of the unconstrained loss on held-out crops. Furthermore, the state splits as $u_t=n_t+(1-t)JD\epsilon+t\,r$. Its detail is the constrained state $n_t$, but its coarse part contains the reference residual $r$ during training and has to be generated at inference. The constrained route removes both the coarse target and this coarse state.

\section{Experiments}

\subsection{Comparison with existing SR methods}\label{sec:system}

\begin{figure}[t]
\centering
\includegraphics[width=\linewidth]{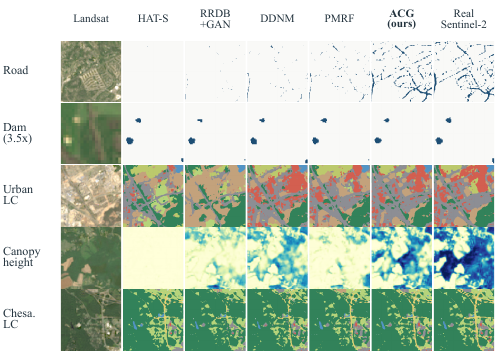}
\caption{Qualitative results.}\label{fig:5}
\end{figure}

\begin{figure}[b]
\centering
\includegraphics[width=\linewidth]{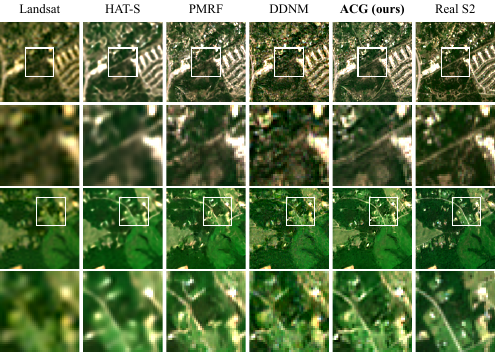}
\caption{SR images in true color, one sample per generator.}\label{fig:vis}
\end{figure}

Table~\ref{tab:2} compares \method\ with regression, cross-sensor, adversarial and generative SR methods, all trained on the same pairs with their official settings. Stochastic methods use one sample per patch, $K=1$. Figures~\ref{fig:5} and~\ref{fig:vis} show a frozen model's predictions on the SR outputs and the SR images.

With the three regression backbones alone, road AP is at most 0.076 and canopy height RMSE is 8.87--8.99\,m. With \method, road AP rises by 0.25--0.29 and canopy height RMSE falls by 4.1--4.6\,m for each backbone. By construction, HAT + \method\ has the calibrated 30\,m view of HAT-S, so this gain comes from the generated detail. Averaged over the three architectures of Table~\ref{tab:2}, HAT + \method\ closes 86\% of the gap between HAT-S and real Sentinel-2 on canopy height, 79\% on Chesa.\ LC, 67\% on roads, 55\% on Urban LC and 31\% on dams. An \method\ model has the best mean score on all five tasks, and HAT + \method\ beats every existing method on 14 of the 15 frozen models. Against the best existing method on each frozen model, HAT + \method\ raises road AP by 0.034--0.055 and urban mIoU by 0.025--0.030 and lowers canopy height RMSE by 0.27--0.73\,m.

However, the one exception among the 15 frozen models is the SegFormer-B5 dam model, where OFTSR is best and every backbone scores lower with \method\ than alone. Table~\ref{tab:rely} shows that the tasks differ in the detail they rely on. Without any detail, the dam models still reach a mean F1 of 0.495 against 0.594 with all detail, whereas the road models reach a mean AP of 0.096 against 0.472. Dams also rely on the coarsest detail, because detail down to 20\,m already raises dam F1 to 0.570. In contrast, the canopy height models need the finest detail and gain most from \method. Consistent with this, removing detail finer than 15\,m from \method\ samples worsens road and canopy height scores for every architecture and barely changes dam scores. Across the three dam models, the F1 change with \method\ grows with reliance on detail, as the supplementary material shows.

\begin{table}[!h]
\centering
\caption{Frozen models on real Sentinel-2 with its detail kept down to a given scale. None keeps only the coarse part $JDx$. Means over the three architectures.}\label{tab:rely}
\small
\setlength{\tabcolsep}{3pt}\renewcommand{\arraystretch}{0.9}
\resizebox{\linewidth}{!}{\begin{tabular}{lcccccc}
\toprule
 & \multicolumn{6}{c}{Detail kept} \\
\cmidrule(lr){2-7}
 & None & 30\,m & 20\,m & 15\,m & 12\,m & All \\
\midrule
Road AP $\uparrow$ & 0.096 & 0.104 & 0.231 & 0.397 & 0.451 & 0.472 \\
Dam F1 $\uparrow$ & 0.495 & 0.513 & 0.570 & 0.587 & 0.595 & 0.594 \\
Urban LC mIoU $\uparrow$ & 0.357 & 0.362 & 0.401 & 0.427 & 0.440 & 0.444 \\
Canopy RMSE $\downarrow$ & 8.84 & 8.83 & 8.19 & 5.46 & 4.37 & 3.94 \\
Chesa.\ LC mIoU $\uparrow$ & 0.420 & 0.425 & 0.455 & 0.479 & 0.487 & 0.486 \\
\bottomrule
\end{tabular}}
\end{table}

On all test patches, PSNR and learned perceptual image patch similarity (LPIPS) are 32.06\,dB and 0.343 for \method, 32.44\,dB and 0.371 for PMRF, 33.89\,dB and 0.355 for HAT-S and 32.44\,dB and 0.432 for bicubic interpolation. Figure~\ref{fig:teaser}(b) plots PSNR against the gap, the share of the score difference between bicubic and real Sentinel-2 that an SR output leaves unclosed, averaged over the 15 frozen models. HAT-S has the highest PSNR but is among the least usable, whereas \method\ leaves the smallest gap at lower PSNR.

\subsection{Public models}\label{sec:public}

\begin{table}[t]
\centering
\caption{Public Sentinel-2 models. Bold: best method.}\label{tab:public}
\small
\setlength{\tabcolsep}{3pt}\renewcommand{\arraystretch}{0.85}
\resizebox{\linewidth}{!}{\begin{tabular}{lcccc}
\toprule
 & \makecell{Height RMSE (m)\\Lang~\cite{Lang2023CanopyHeight} $\downarrow$} & \makecell{Fields IoU\\FTW~\cite{Kerner2025FTW} $\uparrow$} & \makecell{Fields IoU\\DA~\cite{Lavreniuk2025DelineateAnything} $\uparrow$} & \makecell{Water IoU\\OWM~\cite{Wright2025OmniWaterMask} $\uparrow$} \\
\midrule
Real Sentinel-2 & 0.13 & 0.754 & 0.550 & 0.780 \\
\midrule
Bicubic & 8.90 & 0.428 & 0.285 & 0.532 \\
Deep-Harm. & 8.81 & 0.488 & 0.344 & 0.629 \\
TTST & 8.36 & 0.506 & 0.378 & 0.604 \\
RRDB+GAN & 4.25 & 0.555 & 0.389 & 0.769 \\
OFTSR & 5.17 & 0.568 & 0.359 & 0.688 \\
DDNM & 3.44 & 0.490 & 0.352 & 0.735 \\
PMRF & 4.02 & 0.579 & 0.324 & 0.696 \\
\midrule
HAT-S & 8.99 & 0.475 & 0.362 & 0.610 \\
SEN2SR & 8.80 & 0.486 & 0.359 & 0.703 \\
ESC & 9.10 & 0.516 & 0.340 & 0.556 \\
\midrule
HAT + \method & \textbf{2.77} & \textbf{0.586} & 0.444 & 0.754 \\
SEN2SR + \method & 3.18 & 0.576 & \textbf{0.468} & \textbf{0.773} \\
ESC + \method & 2.94 & 0.573 & 0.453 & 0.702 \\
\bottomrule
\end{tabular}}
\end{table}

The frozen models of Section~\ref{sec:system} were all trained by us. We now repeat the comparison on four public Sentinel-2 models that others trained and released. Table~\ref{tab:public} shows that regression inputs also cost these models much of their accuracy. For example, heights predicted from HAT-S differ by 8.99\,m from those on Sentinel-2, and FTW field IoU falls from 0.754 to 0.475. In contrast, every backbone does better with \method\ than alone. Moreover, the best existing method differs by model, namely DDNM on height, PMRF on FTW fields and RRDB+GAN on DA fields and on water. An \method\ model beats the best existing method on all four. The canopy height model was trained on height targets other than our labels, so we compare its prediction on each input with its prediction on all bands of the Sentinel-2 scene. For every method, the input bands not produced by the SR models come from this scene. The real Sentinel-2 row takes the four 10\,m bands from our paired patch, which changes the prediction by 0.13\,m.

\subsection{Ablations}\label{sec:abl}

Table~\ref{tab:abl} lists the ablations of HAT + \method, and we examine the constraint, readout over samples, Euler steps and anchor calibration in order. Removing the constraint gives the unconstrained generator of Section~\ref{sec:proj} before projection. Road AP falls from 0.338 to 0.303 and canopy height RMSE rises from 4.63 to 5.84\,m, whereas dam F1 rises from 0.504 to 0.518. Averaging predictions over eight samples raises road AP from 0.338 to 0.375. In contrast, reading the pixel-averaged image of the same samples lowers road AP to 0.142 and raises canopy height RMSE to 8.36\,m. At 24 Euler steps, \method\ improves canopy height RMSE from 4.63 to 4.42\,m, and the supplementary material shows that it stays ahead of the 24-step projected unconstrained generator on roads and canopy height for every architecture. Removing the anchor calibration changes AP, F1 and mIoU by at most 0.003 and canopy height RMSE by 0.02\,m. We keep the calibration because it makes the anchor linearly unbiased for $Dx$ on the fitting patches, a property of the optimal 30\,m view of Section~\ref{sec:ops}. On one RTX 5090, \method\ takes 0.90\,s per patch with one sample, compared with 1.47\,s for PMRF and 1.58\,s for OFTSR.

\begin{table}[t]
\centering
\caption{Ablations of HAT + \method. Means over the three architectures, one sample per patch unless noted.}\label{tab:abl}
\small
\setlength{\tabcolsep}{2.2pt}\renewcommand{\arraystretch}{0.9}
\resizebox{\linewidth}{!}{\begin{tabular}{lccccc}
\toprule
 & \makecell{Road\\AP $\uparrow$} & \makecell{Dam\\F1 $\uparrow$} & \makecell{Urban\\mIoU $\uparrow$} & \makecell{Canopy\\RMSE $\downarrow$} & \makecell{Chesa.\\mIoU $\uparrow$} \\
\midrule
\method, 12 steps, $K=1$ & 0.338 & 0.504 & 0.371 & 4.63 & 0.457 \\
Unconstrained, unprojected & 0.303 & 0.518 & 0.354 & 5.84 & 0.441 \\
Unconstrained, projected & 0.315 & 0.513 & 0.357 & 5.82 & 0.447 \\
\midrule
$K=8$, predictions averaged & 0.375 & 0.508 & 0.383 & 4.56 & 0.462 \\
$K=8$, mean sample read once & 0.142 & 0.491 & 0.322 & 8.36 & 0.407 \\
24 Euler steps & 0.340 & 0.500 & 0.368 & 4.42 & 0.458 \\
Raw anchor, $\mathcal C_g=I$ & 0.335 & 0.502 & 0.374 & 4.65 & 0.457 \\
\bottomrule
\end{tabular}}
\end{table}

\begin{table}[b]
\centering
\caption{Coarse error and detail power by scale on all test patches. Coarse error: relative error of the 30\,m view against real Sentinel-2. Detail power: relative to real Sentinel-2.}\label{tab:diag}
\small
\setlength{\tabcolsep}{2.4pt}\renewcommand{\arraystretch}{0.9}
\resizebox{\linewidth}{!}{\begin{tabular}{lccccccc}
\toprule
 & \multicolumn{3}{c}{Coarse error} & \multicolumn{4}{c}{Detail power} \\
\cmidrule(lr){2-4}\cmidrule(lr){5-8}
Scale (m) & 240--80 & 80--44 & 44--30 & 30--20 & 20--15 & 15--12 & 12--10 \\
\midrule
HAT-S & 0.091 & 0.082 & 0.273 & 0.30 & 0.07 & 0.15 & 0.00 \\
PMRF & 0.114 & 0.147 & 0.436 & 0.90 & 0.72 & 0.68 & 0.56 \\
Unconstrained, unprojected & 0.095 & 0.097 & 0.412 & 0.70 & 0.72 & 0.73 & 0.66 \\
Unconstrained, projected & 0.090 & 0.082 & 0.274 & 0.70 & 0.72 & 0.73 & 0.66 \\
\method & 0.090 & 0.082 & 0.274 & 0.95 & 1.00 & 0.97 & 0.90 \\
\bottomrule
\end{tabular}}
\end{table}

\subsection{The projection gap}\label{sec:matched}

We call the utility difference between the constrained generator and the projected unconstrained generator of Section~\ref{sec:proj} the projection gap. This gap favors the constrained generator on 14 of the 15 frozen models, as the supplementary material reports per architecture.

Projection restores the 30\,m view. Table~\ref{tab:diag} shows that at scales of 80--44\,m, projection lowers the coarse error against real Sentinel-2 from 0.097 to 0.082, the level of the constrained generator. However, Table~\ref{tab:abl} shows that it raises the road AP of the unconstrained generator by only 0.012 and lowers its canopy height RMSE by only 0.02\,m. The projected unconstrained generator shares the anchor, conditioning and network with \method\ and already improves on PMRF on roads and canopy height. Training within the constraint improves road AP by a further 0.023 and canopy height RMSE by a further 1.19\,m. Therefore, satisfying the anchor at the output does not reproduce the utility of detail learned within the constraint.

\begin{figure}[t]
\centering
\includegraphics[width=\linewidth]{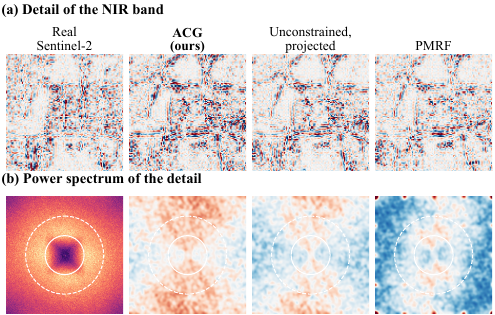}
\caption{Detail of one canopy height patch. \panel{a} NIR detail $Nx$. \panel{b} Its power spectrum, shown relative to real Sentinel-2 for the generators, with red for more power and blue for less. The solid and dashed circles mark 30\,m and 15\,m.}\label{fig:spectrum}
\end{figure}

\begin{table}[b]
\centering
\caption{Detail power transfer. Means over the three architectures, one sample per patch. Rows ``at X power'' scale the detail of the first row of their block to the detail power of X with the gain of Section~\ref{sec:matched}.}\label{tab:amp}
\small
\setlength{\tabcolsep}{2.2pt}\renewcommand{\arraystretch}{0.9}
\resizebox{\linewidth}{!}{\begin{tabular}{lccccc}
\toprule
 & \makecell{Road\\AP $\uparrow$} & \makecell{Dam\\F1 $\uparrow$} & \makecell{Urban\\mIoU $\uparrow$} & \makecell{Canopy\\RMSE $\downarrow$} & \makecell{Chesa.\\mIoU $\uparrow$} \\
\midrule
Unconstrained, projected & 0.315 & 0.513 & 0.357 & 5.82 & 0.447 \\
\quad at \method\ power & 0.322 & 0.515 & 0.363 & 5.33 & 0.451 \\
\quad at Sentinel-2 power & 0.327 & 0.513 & 0.365 & 5.29 & 0.452 \\
\midrule
\method & 0.338 & 0.504 & 0.371 & 4.63 & 0.457 \\
\quad at unconstrained power & 0.334 & 0.501 & 0.371 & 5.09 & 0.456 \\
\quad at Sentinel-2 power & 0.339 & 0.499 & 0.370 & 4.63 & 0.457 \\
\bottomrule
\end{tabular}}
\end{table}

After projection, the two generators share the 30\,m view of the anchor. Therefore, the difference lies in their detail, which Table~\ref{tab:diag} and Figure~\ref{fig:spectrum} examine. On all test patches, the constrained generator's detail has 0.90 to 1.00 of the Sentinel-2 power at every scale, whereas the unconstrained generator's detail has 0.66 to 0.73, which projection leaves unchanged. The constrained generator's detail is more useful, but the detail error of its samples, the second term of Eq.~(\ref{eq:errsplit}), is 17\% higher than the unconstrained generator's, so higher utility comes at a higher pixel error.

The coarse state of the unconstrained generator explains part of the projection gap. The constrained and unconstrained generators reach the same null-space flow-matching error on held-out crops, the first term of Eq.~(\ref{eq:prop}). For the unconstrained generator, this error is measured on states built as in training, whose coarse part contains the anchor residual of the reference image. Replacing this residual by that of another crop raises the error from 0.534 to 0.635, so the detail velocity depends on the coarse state. At inference the unconstrained generator has to produce this coarse part itself. Prescribing the reference coarse path instead, a privileged diagnostic, raises the detail power and recovers 0.018 of the 0.023 road AP gap and 0.52\,m of the 1.19\,m canopy height gap. A residual from another location raises the detail power as much and recovers as much on canopy height but nothing on roads, as the supplementary material reports. In contrast, the constrained velocity has no coarse state and reads only the anchor.

We next test how much of the projection gap detail power alone explains. A fixed spectral gain has one factor per band and radial frequency, equal to the square root of the ratio of two detail powers. The gain toward \method\ is estimated from both generators' outputs on the task training patches. It scales the null-space part of a test output and then restores the 30\,m view. Table~\ref{tab:amp} shows that at the power of \method\ the projected unconstrained generator recovers 0.49\,m of the 1.19\,m canopy height gap and 0.007 of the 0.023 road AP gap. Reduced to the unconstrained power, \method\ loses 0.46\,m in canopy height RMSE and keeps road and landcover scores within 0.004.

However, at the power of \method, the projected unconstrained generator stays behind \method\ on roads, canopy height and both landcover tasks for every architecture, on average by 0.016 in road AP and 0.70\,m in canopy height RMSE. Likewise, PMRF at the power of \method\ improves on canopy height but stays behind \method\ on every task for every architecture, as the supplementary material reports.

\section{Conclusion}

We presented anchor-constrained generation and a benchmark for reusing frozen Sentinel-2 models on Landsat. On this benchmark, \method\ beats every existing method on 14 of the 15 frozen models, and four models released by others score best on \method\ inputs. Projecting onto the anchor after sampling restores the 30\,m view without changing the detail. In contrast, training within the null space provides the detail that frozen models reward. The two routes are equivalent for exact generators, as Section~\ref{sec:proj} shows, so the difference in utility is a property of the finite trained flow. The constrained generator's detail has nearly the power of real Sentinel-2 detail and a larger error than the projected generator's. Likewise, the method with the highest PSNR is among the least usable. Imposing a constraint during training therefore changes what a generator learns, and the best input for a frozen model is not the most pixel-faithful one.

\paragraph{Limitations.} The anchor fixes the coarse content of every output, so its errors reach the frozen models unchanged. Tasks that rely mainly on detail coarser than 20\,m, such as dams, gain less. We test four bands from Landsat 8/9 to Sentinel-2 at a factor of three. Other sensor pairs require their own $D$ and anchor.

%% file: sec/supp.tex
\clearpage
\raggedbottom
\setcounter{section}{0}\setcounter{table}{0}\setcounter{figure}{0}\setcounter{equation}{0}
\renewcommand{\thesection}{S\arabic{section}}
\renewcommand{\thetable}{S\arabic{table}}
\renewcommand{\thefigure}{S\arabic{figure}}
\renewcommand{\theequation}{S\arabic{equation}}
\renewcommand{\theHsection}{S\arabic{section}}
\renewcommand{\theHtable}{S\arabic{table}}
\renewcommand{\theHfigure}{S\arabic{figure}}
\renewcommand{\theHequation}{S\arabic{equation}}
\twocolumn[{\null\vskip .375in
\begin{center}{\Large\bf \input{sec/title}\\[4pt]\large Supplementary Material\par}\vspace*{12pt}\end{center}
{\centering
\captionof{table}{Claims of the main paper, their comparisons and supporting evidence. Unprefixed table and section numbers refer to the main paper, and S-prefixed numbers refer to this supplement. Counts are over the 15 frozen models or the four public models.}\label{tab:index}
\footnotesize
\setlength{\tabcolsep}{4pt}
\renewcommand{\arraystretch}{1.1}
\begin{tabular}{@{}>{\raggedright\arraybackslash}p{0.2\textwidth}>{\raggedright\arraybackslash}p{0.25\textwidth}>{\raggedright\arraybackslash}p{0.37\textwidth}>{\raggedright\arraybackslash}p{0.12\textwidth}@{}}
\toprule
Claim and location & Comparison & Numbers & Evidence \\
\midrule
ACG improves all three regression backbones. Abstract and Section~5.1 & Each backbone with ACG against the same backbone alone & Better scores on 14 of 15 frozen models and 4 of 4 public models for HAT-S, SEN2SR and ESC. The exception is the SegFormer-B5 dam model. & Tables~2 and~4, \cref{tab:counts} \\
ACG beats every existing method on 14 of the 15 frozen models. Section~5.1 & HAT + ACG against the best existing method for each frozen model & HAT + ACG wins on 14 of 15 frozen models. The exception is the SegFormer-B5 dam model, where OFTSR is best.{} All three training runs give the same count. & Table~2, \cref{tab:counts}, \cref{tab:runs} \\
ACG gives the best input for the public models. Section~5.2 & Each ACG variant against the best existing method for each public model & An ACG variant gives the best input for every public model. HAT + ACG wins on 3 of 4 public models, SEN2SR + ACG on 3 of 4 and ESC + ACG on 2 of 4. & Table~4, \cref{sec:spublic} \\
Training within the constraint serves frozen models better than projection after sampling. Section~5.4 & ACG against the projected unconstrained generator with the same anchor, network and budget & ACG wins on 14 of 15 frozen models at 12 Euler steps.{} The three training runs give 14, 13 and 13 of 15.{} At 12 steps, ACG is higher by 0.019 to 0.026 road AP and lower by 1.12 to 1.28\,m canopy height RMSE. At 24 steps, it is higher by 0.014 to 0.018 road AP and lower by 0.86 to 1.09\,m canopy height RMSE. & \cref{tab:matchedci}, \cref{tab:runs} \\
Detail power explains part of the projection gap. Section~5.4 & Projected unconstrained generator scaled to the detail power of ACG, compared with unscaled output and ACG & Scaling recovers 0.49\,m of the 1.19\,m canopy height gap and 0.007 of the 0.023 road AP gap. & Table~7, \cref{tab:ampci} \\
Coarse state explains part of the projection gap. Section~5.4 & Unconstrained generator with prescribed coarse paths against its own projected path and ACG & The reference path recovers 0.018 of the 0.023 road AP gap and 0.52\,m of the 1.19\,m canopy height gap. & \cref{tab:orng} \\
Clipped outputs stay close to the anchor. Section~4.3 & Clipped ACG outputs against the anchor on 20 test patches per task & 0.11\% of pixels reach a clipping bound, and the 30\,m view deviates from the anchor by 0.43\% of the anchor root-mean-square on average. & \cref{sec:impl} \\
Conditional mean is the optimal 30\,m view. Section~4.1 & Estimators whose detail follows the conditional law of $Nx$, compared by 30\,m view & Expected error is smallest when the 30\,m view equals the conditional mean. & \cref{sec:prop} \\
\bottomrule
\end{tabular}
\par\vspace{1.5em}}
}]

\noindent Unless stated otherwise, ``\method'' denotes the default configuration of the main paper, namely the HAT-S backbone, calibrated anchor, null-space constraint, 120k training iterations, 12 Euler steps and one sample per patch, $K=1$. Differences are A $-$ B for average precision (AP), F1 and mean intersection over union (mIoU), and B $-$ A, the root-mean-square error (RMSE) reduction, for canopy height. They are computed from unrounded scores. B5 / U / S denote SegFormer-B5, U-Net and Swin-T.

\noindent The sections are organized as follows. \Cref{sec:sbench} describes the image pairs, label sources, frozen models and splits. \Cref{sec:impl} gives the training settings, the finite operators, anchor preservation after clipping, the loss decomposition, anchor calibration and timing. \Cref{sec:prop} proves the result on the optimal 30\,m view. \Cref{sec:sgap,sec:samp} give the per-architecture numbers for the projection gap and the detail power transfer, and \cref{sec:srange} gives the coarse-state diagnostic. \Cref{sec:srely} measures the detail that each task relies on, and \cref{sec:sread} reports the readout order, image fidelity and the utility gap. \Cref{sec:spublic} gives the sources of the public models and how we run them, and \cref{sec:simg} shows the SR images.

\section{Benchmark and evaluation interface}\label{sec:sbench}

This section details the benchmark of Section~3 of the main paper.

\begin{table}[t]
\centering
\caption{The five tasks of the benchmark. Resolution is that of the label source. The tasks use 2,095 unique test patches, some of which serve more than one task. LC denotes landcover and Chesa.\ denotes Chesapeake.}\label{tab:tasks}
\footnotesize
\setlength{\tabcolsep}{3pt}
\resizebox{\linewidth}{!}{\begin{tabular}{@{}llclr@{}}
\toprule
Task & Label source & Resolution & Metric & Patches \\
\midrule
Road & Microsoft road detections~\cite{MSRoadDetections} & Vector & AP $\uparrow$ & 948 \\
Dam & State farm-dam maps~\cite{DPIRD083FarmDams,VicFarmDams} & Vector & F1 $\uparrow$ & 269 \\
Urban LC & EcoVision~\cite{EcoVision2025} & 0.5\,m & mIoU $\uparrow$ & 155 \\
Canopy height & NAIP-CHM~\cite{NAIPCHM2026} & 0.6\,m & RMSE (m) $\downarrow$ & 693 \\
Chesa. LC & Chesapeake Bay LULC~\cite{ChesapeakeLULC2024} & 1\,m & mIoU $\uparrow$ & 240 \\
\bottomrule
\end{tabular}}
\end{table}

\paragraph{Image pairs.} Landsat images are Collection 2 Tier 1 Level-2 surface reflectance of Landsat 8 and 9, and Sentinel-2 images are Level-2A surface reflectance from the harmonized collection. The two acquisitions of a pair are at most 24 hours apart, and within one hour for 90\% of the acquisition pairs, with a median of 19 minutes. Landsat pixels are masked with the QA\_PIXEL and QA\_RADSAT bands and Sentinel-2 pixels with Cloud Score+ at a threshold of 0.60, and a patch is kept when at least 98\% of its pixels are valid. Both images are exported on one UTM grid in which a 30\,m pixel covers $3\times3$ pixels of 10\,m. A constant sub-pixel shift between the two images is estimated per pair and, when the estimate is reliable, removed from the Landsat image by a Fourier phase shift. Pairs without a reliable estimate are not used to train the SR models. The SR training pairs exclude every acquisition pair that contains a test patch.

\paragraph{Tasks.} \Cref{tab:tasks} lists the five tasks, which contain 2,305 patch--task records over 2,095 unique patches in 173 scene groups. Road is scored by AP over the 15 probability thresholds $k/15$ for $k=0,\dots,14$, with precision and recall at every threshold pooled over all masked test pixels. A pixel is predicted positive at $p\ge k/15$, and AP sums the precision at each threshold times the decrease in recall to the next threshold, with zero recall after the last threshold. Dam is scored by binary F1 at $p>0.5$, Urban landcover (Urban LC) and Chesapeake landcover (Chesa.\ LC) are scored by mIoU over seven classes and Canopy height is scored by RMSE in meters. Dam labels come from the farm-dam maps of Western Australia and Victoria, and Urban LC merges the eight EcoVision classes into seven by joining roads with other impervious surfaces. Canopy height combines two test sources labeled by the same National Agriculture Imagery Program (NAIP) canopy height model, with 487 patches of the conterminous United States in 26 scenes and 206 Chesapeake patches in 18 scenes. They share the same frozen height models, and the metric pools pixel-level statistics over both.

\paragraph{Frozen models.} Each task uses fixed checkpoints of SegFormer-B5 with the MiT-B5 encoder, a U-Net with a ConvNeXt V2-Nano encoder and Swin-T + UPerNet, all initialized from ImageNet weights with the first layer extended to the four bands B2, B3, B4 and B8. Inputs are reflectance standardized per band with statistics from 200 task patches, stored with the model. Each frozen model is trained on real Sentinel-2 only, using random $224\times224$ crops, batch 16 and random $90^\circ$ rotations and flips. Training uses AdamW with weight decay $10^{-4}$ and a one-cycle schedule with 10\% warm-up for 4,000 iterations. The peak learning rate is $3\times10^{-4}$ for U-Net and $2\times10^{-4}$ for SegFormer-B5 and Swin-T. The last checkpoint is kept and no validation set is used. Losses are masked pixel means, namely cross-entropy for landcover, binary cross-entropy for road and dam and smooth-L1 with $\beta=1$\,m for canopy height. At inference, landcover predictions take the argmax, dam predictions use $p>0.5$ and canopy height predictions are clipped below at 0\,m.

\paragraph{Labels and splits.} Classes take the largest area share in each 10\,m pixel. Road pixels are positive at a road-surface share $\ge 0.25$ and negative at 0, whereas dam pixels are positive at $\ge 0.5$ and negative at $\le 0.1$. Pixels in between are ignored. The Urban LC classes are impervious, grass or shrub, trees, soil, buildings, water and agriculture. The Chesa.\ LC classes are other impervious, low vegetation, tree canopy, barren, structures, water and roads. Label pixels below 95\% valid coverage are masked, and patches with less than 20\% usable labeled pixels are dropped. These two thresholds apply to labels, in contrast to the 98\% valid-pixel threshold applied to the image pairs. Each frozen model reads the central $2\times2$ crops of size $224\times224$ from every $576\times576$ patch. These crops start at pixels 64 and 288 along each axis, so every score uses rows and columns 64 to 511. The frozen models are trained and tested on a 70/30 random split of whole patches, and \cref{tab:tasks} counts the test patches. The Chesapeake height patches are test-only and read by the canopy height models.

\paragraph{Public models.} The four publicly released models keep their released weights, band order, input scaling and decision rule. \Cref{sec:spublic} gives their protocols.

\section{Implementation}\label{sec:impl}

This section gives the training recipes, finite operators, loss decomposition of Section~4.4 of the main paper, anchor calibration and timing protocol.

\begin{table}[t]
\centering
\caption{Training and sampling settings of \method\ and of the PMRF adaptation.}\label{tab:impl}
\footnotesize
\setlength{\tabcolsep}{3pt}
\renewcommand{\arraystretch}{1.1}
\begin{tabular}{@{}>{\raggedright\arraybackslash}p{0.22\linewidth}>{\raggedright\arraybackslash}p{0.36\linewidth}>{\raggedright\arraybackslash}p{0.36\linewidth}@{}}
\toprule
Item & HAT + \method & PMRF adaptation \\
\midrule
Regression input & HAT-S, 120k updates & HAT-S, 120k updates \\
Role of regression & Coarse anchor for condition and constraint & Noisy initial state for transport \\
Generator & Conditional U-Net, projected velocity & Official HDiT XL2 \\
Flow training & Scratch, 120k updates & 120k updates \\
Batch / crop & 24 / $96\times96$ & 24 / $96\times96$ \\
Optimizer & AdamW & AdamW \\
Learning rate & $2\times10^{-4}$ & $5\times10^{-4}$ \\
Weight decay & None & 0.01 \\
Other optimizer settings & 1,000 warm-up steps, gradient clipping at 1.0 and EMA decay 0.999 & Betas 0.9 and 0.95 \\
Time sampling & Logit-normal, $t=\mathrm{sigmoid}(\xi)$ with $\xi\sim\mathcal N(0,1)$ & Stratified uniform \\
Sampling & 12-step Euler & 25-step Euler \\
Stochastic readout & $K=1$ & $K=1$ \\
Task losses & None & None \\
\bottomrule
\end{tabular}
\end{table}

\paragraph{Network and context.} The velocity network is a U-Net with widths 64/128/192/256, three downsamplings, self-attention at the lowest resolution, sinusoidal time embedding and a zero-initialized output layer. The anchor context $\psi(c)=\lambda Jc$ is concatenated with the state on the 10\,m grid, which avoids learned upsampling, and the factor $\lambda=10$ scales reflectance values near 0.1 to the unit root-mean-square of the state.

\paragraph{Backbones.} HAT-S, ESC and SEN2SR are trained on the same pairs for 120k updates each with L1 loss and their released architectures. SEN2SR uses a learned low-frequency reference and MSRResNet. Each backbone has its own calibrated anchor and generator trained with the recipe in \cref{tab:impl}.

\paragraph{Baselines.} Deterministic comparisons include bicubic interpolation, HAT-S, SEN2SR, Deep-Harmonization~\cite{DeepHarmonization2024}, TTST~\cite{TTST2024} and ESC on the benchmark's four-band, $3\times$ interface. The Michel RRDB+GAN~\cite{Michel2024} adaptation uses its cross-sensor adversarial formulation. The OFTSR~\cite{OFTSR2026} row is its paired conditional-flow teacher, sampled with eight Euler steps. The DDNM~\cite{DDNM2023} row applies its range replacement in a learned unconditional Sentinel-2 rectified-flow prior. PMRF~\cite{PMRF2025} uses the official hourglass diffusion transformer (HDiT) backbone and its regression-initialized flow stage. Baselines follow their official settings.

\paragraph{PMRF sampling.} The PMRF source is the whole-patch HAT-S prediction divided by the training 99th percentile of each band, about 0.217/0.294/0.444/0.527, plus Gaussian noise of standard deviation 0.1. Sampling uses the exponential moving average (EMA) of the weights with decay 0.9999 and 25 Euler updates. Velocities are evaluated in $96\times96$ windows, the training size, at stride 80 with linear overlap ramps.

\begin{figure*}[t]
\centering
\includegraphics[width=\textwidth]{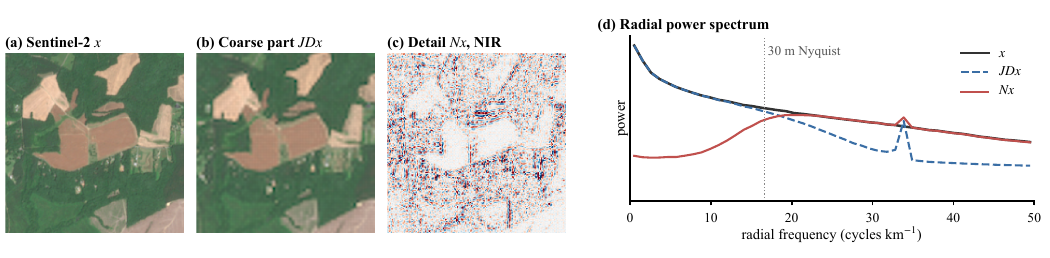}
\caption{Coarse part and detail of one Sentinel-2 test patch under Eq.~(1) of the main paper, with the operators used in all experiments. Thumbnails show a 1.9\,km window, and spectra use the whole 5.76\,km patch, mean over the four bands. \panel{a} The image $x$. \panel{b} Its coarse part $JDx$, which the anchor term $Jc$ predicts. \panel{c} The near-infrared (NIR) band of its detail $Nx$, the training target of the generator. \panel{d} Radial power spectra of the three. The two parts are orthogonal in pixel space and overlap in frequency, because $JDx$ keeps power above the 30\,m Nyquist and $Nx$ carries most of the power beyond it.}\label{fig:decomp}
\end{figure*}

\paragraph{Finite operators.} \Cref{fig:decomp} shows the split $x=JDx+Nx$ on a real patch. The main paper uses an ideal right inverse $J$ with $DJ=I$ and $N=I-JD$. In the implementation, $J_h$ and $N_h$ denote their reflection-boundary versions on a finite patch, and with the per-band detail scale $s$ they define
\begin{equation}
\begin{gathered}
\tilde c=c+0.002\eta,\qquad n_{\rm ref}=N_h\big((N_hx)/s\big),\\
n_0=N_h\epsilon,\qquad n_t=(1-t)n_0+t\,n_{\rm ref},
\end{gathered}
\end{equation}
where $c$ is the anchor, $x$ the paired Sentinel-2 image, $\epsilon\sim\mathcal N(0,I)$ the initial noise, $t\in[0,1]$ the flow time and $\eta\sim\mathcal N(0,I)$ an anchor perturbation used during training only. During training the velocity network receives the condition $10J_h\tilde c$, and the loss excludes six pixels at each edge. At inference, the condition is $10J_hc$ and the output is $J_hc+s\,n_1$, clipped to $[0,1.5]$. On 20 test patches per task, 0.11\% of the output pixels reach a clipping bound, and the 30\,m view of the clipped output deviates from the anchor by 0.43\% of the anchor root-mean-square on average.

\paragraph{Projection after sampling.} The unconstrained variant keeps the anchor, condition, network, scale and recipe but learns the full residual $u_{\rm ref}=(x-J_hc)/s$ with unprojected noise and velocity. Its samples $u$ need not satisfy $Du=c$. Endpoint projection maps them to $u+J_h(c-Du)$, followed by the same clipping.

\paragraph{Loss decomposition.} This paragraph reports the two terms of the objective decomposition in Section~4.4 of the main paper. Held-out probes evaluate the EMA weights of both generators on 5,272 crops, four from each of the 1,318 validation patches in 19 scenes. These patches are held out from backbone and generator training and used to fit the anchor calibration. The anchor is computed on the whole Landsat patch as in evaluation, and the times are logit-normal as in training. The flow-matching errors below are mean squared errors in the normalized units of the state $n_t$. On these held-out crops, the null-space flow-matching error, which is the first term of Eq.~(7) of the main paper, is 0.536 for the constrained generator and 0.534 for the unconstrained generator. The coarse term makes up 24\% of the unconstrained loss. For the unconstrained generator, removing the anchor residual from the state raises this null-space error to 0.582. Replacing only the anchor residual with that of another crop raises it to 0.635, and replacing the whole coarse part of the state raises it to 0.675. On 960 crops from the training pool, which carries precomputed anchors, the same measurements give null-space flow-matching errors of 0.600 for the constrained generator and 0.597 for the unconstrained generator, with a 23\% coarse share. On these training crops, removing the residual raises the unconstrained error to 0.652, and replacing the whole coarse part raises it to 0.762.

\paragraph{Anchor calibration.} The calibration $\mathcal C_g$ fits one real gain $w_{b,\rho}$ for each band $b$ and each of 16 radial frequency rings $\rho$ of the 30\,m grid. After removing an eight-pixel border and patch means, let $A_b$ and $B_b$ denote the Fourier coefficients of the 30\,m view $Dg(y)$ of the regression output and of the 30\,m view $Dx$ of the paired Sentinel-2 image. Each gain $w_{b,\rho}$ minimizes $\sum|B_b(\omega)-w_{b,\rho}A_b(\omega)|^2$ over the frequencies $\omega$ of ring $\rho$ and over 1,318 held-out patches from 19 scenes. The zero-frequency weight is set to one. With these gains, the least-squares coefficient of $Dx$ on the anchor equals one in every band and non-zero ring on the fitting patches, which is the linear, ring-wise form of the condition $\mathbb E[Dx\mid c]=c$ in Proposition~\ref{prop:1}.

\paragraph{Timing.} Per $576\times576$ patch on one RTX 5090, including the regression stage, \method\ takes 0.90\,s with one sample per patch, 1.49\,s with 24 steps and 4.78\,s with eight samples. By comparison, PMRF takes 1.47\,s with one sample per patch and 3.15\,s with eight batched samples, and OFTSR takes 1.58\,s. With one sample per patch, \method\ is faster than both PMRF and OFTSR. On road AP and canopy height RMSE, \method\ with one sample per patch is also more accurate than PMRF with eight samples, with 0.338 against 0.287 road AP and 4.63 against 6.16\,m canopy height RMSE. Timings are medians over eight patches of $576\times576$ after one warm-up patch on an otherwise idle RTX 5090 with device synchronization, excluding data loading.

\section{Regression anchor and sampled detail}\label{sec:prop}

This section states and proves the result on the optimal 30\,m view of Section~4.1 of the main paper as Proposition~\ref{prop:1}.

\begin{proposition}[Coarse mean, sampled detail]\label{prop:1}
Let $x$ take values in $\mathbb R^d$ with $\mathbb E\|x\|^2<\infty$, let $y$ take values in a standard Borel space, and let $D$, $J$ and $N$ be as in Section~4.1 of the main paper, with $P=JD$. An estimator is a random vector $\widehat x$ with $\mathbb E\|\widehat x\|^2<\infty$ that is conditionally independent of $x$ given $y$. Let $V_C=\mathbb E\|Px-\mathbb E[Px\mid y]\|^2$ and $V_N=\mathbb E\|Nx-\mathbb E[Nx\mid y]\|^2$, so that $V_C+V_N$ is the minimum mean squared error, and let $\mathcal E$ be the set of estimators with $N\widehat x\mid y\overset d=Nx\mid y$ for almost every $y$. Every $\widehat x\in\mathcal E$ satisfies
\begin{equation}
\mathbb E\|\widehat x-x\|^2=\mathbb E\big\|J\big(D\widehat x-\mathbb E[Dx\mid y]\big)\big\|^2+V_C+2V_N .
\label{eq:propid}
\end{equation}
Consequently:
\begin{enumerate}[leftmargin=*,itemsep=1pt,topsep=2pt]
\item every $\widehat x\in\mathcal E$ has error at least $V_C+2V_N$, with equality if and only if $D\widehat x=\mathbb E[Dx\mid y]$ almost surely;
\item $\widehat x^\star=J\,\mathbb E[Dx\mid y]+n$, with $n\mid y\overset d=Nx\mid y$ drawn from independent randomness, lies in $\mathcal E$ and attains this bound;
\item posterior sampling lies in $\mathcal E$ and has error $2V_C+2V_N$, and the posterior mean has error $V_C+V_N$ and lies in $\mathcal E$ if and only if $V_N=0$.
\end{enumerate}
The same holds with $y$ replaced by any statistic $z=z(y)$, for estimators conditionally independent of $x$ given $z$ and with $V_C$ and $V_N$ conditioned on $z$. For $z=c$ and $n\mid c\overset d=Nx\mid c$, the first term of Eq.~(\ref{eq:propid}) for $Jc+n$ is $\mathbb E\|J(c-\mathbb E[Dx\mid c])\|^2$, which vanishes if and only if $\mathbb E[Dx\mid c]=c$ almost surely.
\end{proposition}

\begin{proof}
$P$ and $N$ are complementary orthogonal projectors, so $\|a\|^2=\|Pa\|^2+\|Na\|^2$ for every vector $a$, and $\mathbb E\|\widehat x-x\|^2=\mathbb E\|P\widehat x-Px\|^2+\mathbb E\|N\widehat x-Nx\|^2$. Given $y$, the vectors $N\widehat x$ and $Nx$ are independent by the conditional independence of $\widehat x$ and $x$, and they have the same law by membership in $\mathcal E$. Two independent square-integrable vectors $a$ and $b$ with the same law and mean $\mu$ satisfy $\mathbb E\|a-b\|^2=2\,\mathbb E\|a-\mu\|^2$, because the cross term vanishes. Taking the expectation over $y$ gives $\mathbb E\|N\widehat x-Nx\|^2=2V_N$. For the coarse term, let $\mu_P(y)=\mathbb E[Px\mid y]$. Given $y$, the cross term $\mathbb E[\langle P\widehat x-\mu_P,Px-\mu_P\rangle\mid y]$ factorizes by conditional independence and vanishes because $\mathbb E[Px-\mu_P\mid y]=0$, so $\mathbb E\|P\widehat x-Px\|^2=\mathbb E\|P\widehat x-\mu_P(y)\|^2+V_C$. Since $P=JD$ and $\mathbb E[Px\mid y]=J\,\mathbb E[Dx\mid y]$, this gives Eq.~(\ref{eq:propid}). Item~1 follows because $J$ is injective. For item~2, $NJ=J-JDJ=0$ and $n\in\ker D$ almost surely, so $N\widehat x^\star=n$ and $D\widehat x^\star=\mathbb E[Dx\mid y]$. For item~3, a posterior sample has coarse term $2V_C$ by the same identity for two independent vectors with one law, the posterior mean has error $V_C+V_N$ by the orthogonal split, and its detail is deterministic given $y$. The statement for a statistic $z$ repeats the argument with $z$ in place of $y$.
\end{proof}

\paragraph{Scope.} Proposition~\ref{prop:1} concerns ideal estimators and fixes where regression and generation act. The generator of \method\ is conditioned on the anchor $c$, which is the case $z=c$ of the proposition, and the anchor is the optimal 30\,m view when $\mathbb E[Dx\mid c]=c$. The proposition makes no comparison with estimators constrained on the law of the full image, such as PMRF, whose ideal error can be lower or higher than $V_C+2V_N$. The trained flow is a finite approximation of this class. Its detail has 0.90 to 1.00 of the Sentinel-2 detail power above the 30\,m Nyquist, and the detail error of its samples, the second term of Eq.~(2) of the main paper, is 17\% higher than that of the unconstrained generator. What the finite flow learns within the null space is measured in Section~5.4 of the main paper.

\section{The projection gap}\label{sec:sgap}

This section gives the per-architecture differences behind the projection gap of Section~5.4 of the main paper. \Cref{tab:matchedci} reports these differences at the default 12 Euler steps and at 24 steps.

\begin{table}[t]
\centering
\caption{Per-architecture differences between \method\ and the projected unconstrained generator with the same anchor and recipe, using one sample per patch. The top block uses 12 Euler steps, the default, and the bottom block uses 24 Euler steps. For AP, F1 and mIoU, entries are \method\ minus the comparator. For canopy height, entries are the comparator RMSE minus the \method\ RMSE in m. Positive entries favor \method.}\label{tab:matchedci}
\small
\setlength{\tabcolsep}{2.2pt}
\adjustbox{max width=\linewidth}{\begin{tabular}{llll}
\toprule
Task & B5 & U & S \\
\midrule
\multicolumn{4}{l}{\textit{12 Euler steps: \method\ $-$ unconstrained, projected}} \\
Road AP & +0.019 & +0.024 & +0.026 \\
Dam F1 & $-$0.034 & +0.005 & +0.002 \\
Urban LC mIoU & +0.011 & +0.014 & +0.016 \\
Canopy height (m) & +1.12 & +1.28 & +1.16 \\
Chesa. LC mIoU & +0.006 & +0.012 & +0.014 \\
\midrule
\multicolumn{4}{l}{\textit{24 Euler steps: \method\ $-$ unconstrained, projected}} \\
Road AP & +0.015 & +0.014 & +0.018 \\
Dam F1 & $-$0.040 & +0.003 & +0.003 \\
Urban LC mIoU & +0.004 & +0.006 & +0.008 \\
Canopy height (m) & +0.86 & +1.06 & +1.09 \\
Chesa. LC mIoU & +0.003 & +0.007 & +0.006 \\
\bottomrule
\end{tabular}}
\end{table}

At 12 Euler steps and for any architecture, projection alone changes the unconstrained generator by at most 0.016 road AP, 0.012 dam F1, 0.008 mIoU and 0.05\,m canopy height RMSE.

\paragraph{Training runs.} The tables of the main paper report one training run for each SR model. \Cref{tab:runs} adds two more training runs of the same recipe for HAT + \method\ and for the projected unconstrained generator, while the baselines keep their checkpoints from the main paper. In every training run, HAT + \method\ beats the best existing method of Table~2 of the main paper on 14 of the 15 frozen models, with the SegFormer-B5 dam model as the exception. Against the projected unconstrained generator of the same training run, \method\ wins on 14, 13 and 13 of the 15 frozen models, and every exception is a dam model.

On the other four tasks, \method\ wins on all 12 frozen models in every training run. Counts use unrounded scores.

\begin{table*}[t]
\centering
\caption{Three training runs of the same recipe with one sample per patch and 12 Euler steps. Run 1 is the training run reported in the main paper. Canopy height is reported as RMSE in m.}\label{tab:runs}
\footnotesize
\setlength{\tabcolsep}{2.4pt}
\begin{tabular}{@{}ll*{15}{c}@{}}
\toprule
 & & \multicolumn{3}{c}{Road AP $\uparrow$} & \multicolumn{3}{c}{Dam F1 $\uparrow$} & \multicolumn{3}{c}{Urban LC mIoU $\uparrow$} & \multicolumn{3}{c}{Canopy RMSE (m) $\downarrow$} & \multicolumn{3}{c}{Chesa.\ LC mIoU $\uparrow$} \\
\cmidrule(lr){3-5}\cmidrule(lr){6-8}\cmidrule(lr){9-11}\cmidrule(lr){12-14}\cmidrule(lr){15-17}
Run & Method & B5 & U & S & B5 & U & S & B5 & U & S & B5 & U & S & B5 & U & S \\
\midrule
1 & HAT + \method & 0.329 & 0.345 & 0.340 & 0.458 & 0.406 & 0.648 & 0.372 & 0.366 & 0.375 & 4.44 & 4.63 & 4.81 & 0.462 & 0.445 & 0.465 \\
1 & Unconstrained, projected & 0.310 & 0.322 & 0.314 & 0.491 & 0.401 & 0.646 & 0.361 & 0.352 & 0.359 & 5.57 & 5.91 & 5.97 & 0.456 & 0.433 & 0.451 \\
\midrule
2 & HAT + \method & 0.327 & 0.341 & 0.336 & 0.468 & 0.409 & 0.647 & 0.372 & 0.368 & 0.373 & 4.45 & 4.55 & 4.68 & 0.462 & 0.444 & 0.465 \\
2 & Unconstrained, projected & 0.305 & 0.316 & 0.309 & 0.487 & 0.386 & 0.647 & 0.361 & 0.352 & 0.360 & 5.48 & 5.98 & 6.07 & 0.459 & 0.437 & 0.460 \\
\midrule
3 & HAT + \method & 0.323 & 0.338 & 0.331 & 0.478 & 0.404 & 0.646 & 0.371 & 0.363 & 0.368 & 4.51 & 4.76 & 4.94 & 0.462 & 0.443 & 0.465 \\
3 & Unconstrained, projected & 0.319 & 0.334 & 0.325 & 0.492 & 0.400 & 0.651 & 0.365 & 0.357 & 0.365 & 5.57 & 5.78 & 5.82 & 0.456 & 0.433 & 0.450 \\
\bottomrule
\end{tabular}
\end{table*}

\section{Detail power transfer}\label{sec:samp}

This section defines the spectral gain of Section~5.4 of the main paper and gives the per-architecture differences. The gain scales the null-space part of an output $\widehat x$ to the detail power of another output. A scale of $\ell$\,m denotes the Nyquist frequency of an $\ell$\,m grid, so the scales of Table~6 of the main paper group the 16 radial frequency rings of the 30\,m grid as 2--5, 6--10 and 11--15 and the 24 radial frequency bins of the 10\,m grid as 8--11, 12--15, 16--19 and 20--23. With 24 radial frequency bins up to the 10\,m Nyquist, the gain for band $b$ and bin $m$ is $\gamma_{bm}=\sqrt{S^{\rm target}_{bm}/S^{\rm source}_{bm}}$. Here $S$ is the null-space power on patch interiors, excluding 24 pixels from each patch edge, summed over the patches of all tasks. Scaling keeps $JD\widehat x$ and multiplies the Fourier coefficients of $N\widehat x$ by the gains, which gives $\tilde x$. The scaled output is $\widehat x'=\tilde x+J(D\widehat x-D\tilde x)$, so its 30\,m view equals that of $\widehat x$. All gains are estimated from 80 training patches of each of the five tasks and stay fixed on the test patches. Estimating the gains on the test outputs of the two generators instead changes road AP by at most 0.002 and canopy height RMSE by at most 0.06\,m in every cell. On all test patches, the scaled detail power of both generators lies within 13\% of its target for every task in every group of four bins from bin 8 upward. Furthermore, the mean absolute change of the 30\,m view per pixel and band is at most $1.5\times10^{-5}$ in reflectance. For PMRF, the detail power after scaling reaches 0.92 to 0.94 of its target over all patches. \Cref{tab:ampci} gives the differences per architecture. When scaled to the Sentinel-2 detail power, the projected unconstrained output reaches 1.04--1.06 times the Sentinel-2 detail power across the four bin groups, and \method\ reaches 1.06--1.07 times. The coarse error of Table~6 of the main paper is the sum of $|\mathcal F(D\widehat x-Dx)|^2$ over the 30\,m rings of a scale divided by the sum of $|\mathcal F(Dx)|^2$, pooled over the interiors of all test patches, where $\mathcal F$ denotes the Fourier transform.

\begin{table*}[t]
\centering
\caption{Detail power transfer, reported as per-architecture differences A $-$ B in the order B5 / U / S, using one sample per patch. Each label ``at X power'' scales the detail of the named output to the detail power of X with gains fixed from training patches, and unconstrained denotes the projected unconstrained generator. For canopy height, entries are the RMSE of B minus that of A in m. Positive entries favor A.}\label{tab:ampci}
\small
\setlength{\tabcolsep}{3pt}
\resizebox{\textwidth}{!}{\begin{tabular}{lccccc}
\toprule
Difference & Road AP & Dam F1 & Urban mIoU & Canopy height (m) & Chesa.\ mIoU \\
\midrule
Unconstrained at \method\ power $-$ \method & $-$0.014 / $-$0.016 / $-$0.019 & +0.028 / +0.004 / +0.001 & $-$0.006 / $-$0.009 / $-$0.010 & $-$0.72 / $-$0.74 / $-$0.64 & $-$0.004 / $-$0.007 / $-$0.008 \\
Unconstrained at \method\ power $-$ unconstrained & +0.005 / +0.008 / +0.007 & $-$0.006 / +0.009 / +0.004 & +0.005 / +0.006 / +0.006 & +0.40 / +0.54 / +0.52 & +0.002 / +0.005 / +0.006 \\
Unconstrained at Sentinel-2 power $-$ unconstrained & +0.009 / +0.014 / +0.012 & $-$0.011 / +0.005 / +0.005 & +0.006 / +0.009 / +0.007 & +0.47 / +0.56 / +0.55 & +0.003 / +0.006 / +0.007 \\
\method\ at unconstrained power $-$ unconstrained & +0.016 / +0.019 / +0.022 & $-$0.028 / $-$0.005 / $-$0.002 & +0.011 / +0.014 / +0.015 & +0.83 / +0.76 / +0.60 & +0.006 / +0.008 / +0.013 \\
\method\ at Sentinel-2 power $-$ unconstrained at Sentinel-2 power & +0.011 / +0.010 / +0.015 & $-$0.033 / $-$0.005 / $-$0.001 & +0.003 / +0.005 / +0.007 & +0.67 / +0.71 / +0.61 & +0.003 / +0.006 / +0.006 \\
\method\ at Sentinel-2 power $-$ \method & 0.000 / 0.000 / +0.001 & $-$0.011 / $-$0.004 / +0.001 & $-$0.001 / 0.000 / $-$0.001 & +0.01 / $-$0.01 / 0.00 & $-$0.001 / +0.001 / $-$0.001 \\
\midrule
PMRF at \method\ power $-$ \method & $-$0.065 / $-$0.069 / $-$0.078 & $-$0.039 / $-$0.040 / $-$0.023 & $-$0.024 / $-$0.027 / $-$0.027 & $-$0.99 / $-$0.91 / $-$0.91 & $-$0.019 / $-$0.018 / $-$0.028 \\
PMRF at \method\ power $-$ PMRF & +0.007 / +0.013 / +0.013 & $-$0.006 / +0.007 / +0.001 & +0.001 / +0.002 / +0.003 & +0.67 / +0.76 / +0.64 & +0.003 / +0.010 / +0.010 \\
\bottomrule
\end{tabular}}
\end{table*}

\section{Coarse state of the unconstrained generator}\label{sec:srange}

This section gives the coarse-state control from Section~5.4 of the main paper. The held-out probes of the loss decomposition in \cref{sec:impl} show that the unconstrained network uses the reference-dependent coarse state. \Cref{tab:orng} therefore prescribes the coarse part of its state at every Euler step as $(1-t)JD\epsilon+t\,\tilde r$, advances the null-space part with the learned velocity and projects every output except the first row onto the same anchor. The residual $\tilde r$ is zero, the reference residual $r$ of the paired test image or $r$ rolled circularly by half a patch in whole 30\,m pixels, which gives a residual from another location. The reference path is a privileged diagnostic. Against the unconstrained generator's own projected path, the reference path raises road AP from 0.315 to 0.333 and lowers canopy height RMSE from 5.82 to 5.30\,m, while \method\ reaches 0.338 and 4.63\,m. Therefore, prescribing the reference path recovers 0.018 of the 0.023 road AP gap and 0.52\,m of the 1.19\,m canopy height gap to \method, so part of the projection gap comes from the coarse state that the unconstrained generator has to produce by itself at inference. In contrast, using the residual from another location raises the detail power to 0.73--0.79 and lowers canopy height RMSE to 5.28\,m but leaves road AP at 0.311.

\begin{table}[t]
\centering
\caption{Prescribed coarse paths of the unconstrained generator, using one sample per patch and averaged over the three frozen architectures. The four unconstrained rows after the first use the same endpoint projection, and HAT + \method\ is shown for reference. Power is the detail power relative to Sentinel-2 on patch interiors, given as the range over the four groups of 10\,m bins 8--23.}\label{tab:orng}
\small
\setlength{\tabcolsep}{2.2pt}
\resizebox{\linewidth}{!}{\begin{tabular}{lcccccc}
\toprule
Coarse path & Road AP $\uparrow$ & Dam F1 $\uparrow$ & Urban mIoU $\uparrow$ & Canopy RMSE (m) $\downarrow$ & Chesa.\ mIoU $\uparrow$ & Power \\
\midrule
Own path, unprojected & 0.303 & 0.518 & 0.354 & 5.84 & 0.441 & 0.66--0.73 \\
Own path, projected & 0.315 & 0.513 & 0.357 & 5.82 & 0.447 & 0.66--0.73 \\
Zero residual & 0.309 & 0.512 & 0.352 & 6.07 & 0.447 & 0.58--0.65 \\
Residual from another location & 0.311 & 0.505 & 0.351 & 5.28 & 0.455 & 0.73--0.79 \\
Reference path & 0.333 & 0.519 & 0.364 & 5.30 & 0.458 & 0.72--0.79 \\
\midrule
HAT + \method & 0.338 & 0.504 & 0.371 & 4.63 & 0.457 & 0.90--1.00 \\
\bottomrule
\end{tabular}}
\end{table}

\section{Detail reliance of frozen models}\label{sec:srely}

\begin{figure}[t]
\centering
\includegraphics[width=\linewidth]{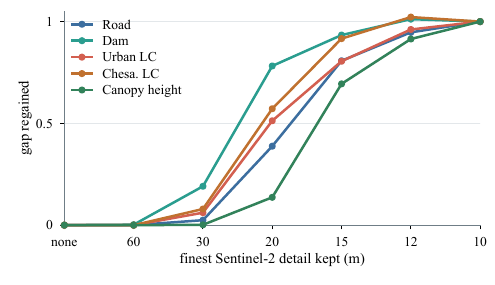}
\caption{Detail reliance curves. Share of the gap between coarse-only and full real Sentinel-2 that the frozen models regain when real Sentinel-2 detail is added back down to the given scale. The share is computed per architecture and then averaged over the three architectures.}\label{fig:bandcurve}
\end{figure}

This section measures how much the frozen models rely on detail at each scale. We intervene on the null-space part of the inputs and keep their 30\,m view. \Cref{tab:bands} gives the per-architecture scores. Removing all detail from real Sentinel-2 lowers road AP to 0.063--0.154, more than doubles canopy height RMSE and cuts dam F1 by 10--26\%. In \cref{fig:bandcurve}, real Sentinel-2 detail is added back from coarse to fine. Each share is computed per architecture from its own coarse-only and full-input scores and then averaged over the three architectures. Detail down to 20\,m regains 0.78 of the dam gap, about half of the landcover gaps and 0.39 of the road gap, whereas it regains only 0.14 of the canopy height gap. The canopy height models need the detail between 15 and 10\,m to approach their full-input scores. Removing the detail finer than 15\,m from \method's samples lowers road AP by 0.035--0.096 and raises canopy height RMSE by 1.10--1.61\,m, close to PMRF. In contrast, dam F1 changes by $-$0.017 to +0.012 and Chesa.\ LC mIoU by $-$0.019 to +0.001.

Among the three dam models, the F1 change with \method\ grows with the model's reliance on detail. The full real detail is worth 0.053 F1 to SegFormer-B5, 0.111 to Swin-T and 0.135 to the U-Net. From Table~2 of the main paper, in the same order, \method\ changes dam F1 by $-$0.011, $+$0.053 and $+$0.082 for HAT-S, by $-$0.056, $+$0.049 and $+$0.067 for SEN2SR and by $-$0.008, $+$0.086 and $+$0.096 for ESC.

\begin{table*}[t]
\centering
\caption{Detail reliance of the frozen models, as B5 / U / S. Coarse only: real Sentinel-2 reduced to its 30\,m view. Full input: real Sentinel-2. Last column: change of the \method\ default when its detail finer than 15\,m is removed. Canopy height: RMSE in m, and its increase in the last column.}\label{tab:bands}
\small
\setlength{\tabcolsep}{8pt}
\begin{tabular}{lccc}
\toprule
Task & Coarse only & Full input & \method\ without detail finer than 15\,m \\
\midrule
Road AP & 0.154 / 0.063 / 0.072 & 0.419 / 0.543 / 0.453 & $-$0.035 / $-$0.096 / $-$0.053 \\
Dam F1 & 0.505 / 0.384 / 0.595 & 0.558 / 0.519 / 0.706 & +0.012 / $-$0.017 / $-$0.005 \\
Urban LC mIoU & 0.365 / 0.343 / 0.363 & 0.438 / 0.444 / 0.448 & $-$0.015 / $-$0.011 / $-$0.005 \\
Canopy height RMSE (m) & 8.79 / 8.95 / 8.79 & 3.87 / 3.81 / 4.15 & +1.51 / +1.61 / +1.10 \\
Chesa.\ LC mIoU & 0.447 / 0.380 / 0.433 & 0.487 / 0.478 / 0.492 & 0.000 / $-$0.019 / +0.001 \\
\bottomrule
\end{tabular}
\end{table*}

\paragraph{Anchor only.} \Cref{tab:aonly} evaluates the frozen models on the anchor alone, $J_hc$ clipped to $[0,1.5]$, which keeps the 30\,m view of HAT + \method\ with no detail. It also evaluates the same anchor combined with the detail of HAT-S. Compared with the anchor alone, HAT + \method\ improves on all 15 frozen models, raising road AP by 0.267 to 0.297 and lowering canopy height RMSE by 4.09 to 4.38\,m. On the SegFormer-B5 dam model, the anchor alone reaches 0.418 F1. Adding the detail of \method\ raises this score to 0.458, whereas adding the detail of HAT-S raises it to 0.474. Therefore, on this model the detail of \method\ helps less than that of HAT-S.

\begin{table*}[t]
\centering
\caption{The calibrated anchor of HAT + \method\ evaluated alone and with added detail, reported as B5 / U / S. Anchor only is $J_hc$ without detail, and Anchor + HAT-S detail replaces the 30\,m view of HAT-S with the anchor. Canopy height is reported as RMSE in m.}\label{tab:aonly}
\small
\setlength{\tabcolsep}{3pt}
\begin{tabular}{@{}lccccc@{}}
\toprule
 & Road AP $\uparrow$ & Dam F1 $\uparrow$ & Urban LC mIoU $\uparrow$ & Canopy RMSE (m) $\downarrow$ & Chesa.\ LC mIoU $\uparrow$ \\
\midrule
HAT-S & 0.076 / 0.073 / 0.063 & 0.469 / 0.324 / 0.595 & 0.298 / 0.263 / 0.282 & 8.88 / 8.99 / 8.95 & 0.414 / 0.306 / 0.334 \\
Anchor only & 0.062 / 0.048 / 0.048 & 0.418 / 0.302 / 0.562 & 0.307 / 0.279 / 0.292 & 8.82 / 8.96 / 8.90 & 0.424 / 0.338 / 0.389 \\
Anchor + HAT-S detail & 0.075 / 0.072 / 0.063 & 0.474 / 0.325 / 0.600 & 0.295 / 0.261 / 0.278 & 8.89 / 8.99 / 8.95 & 0.410 / 0.304 / 0.331 \\
HAT + \method & 0.329 / 0.345 / 0.340 & 0.458 / 0.406 / 0.648 & 0.372 / 0.366 / 0.375 & 4.44 / 4.63 / 4.81 & 0.462 / 0.445 / 0.465 \\
\bottomrule
\end{tabular}
\end{table*}

\section{Readout and fidelity}\label{sec:sread}

\begin{figure}[t]
\centering
\includegraphics[width=\linewidth]{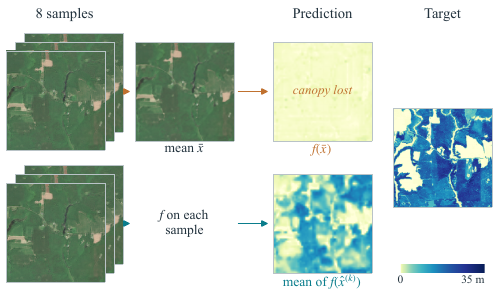}
\caption{Averaging order for a nonlinear frozen height model. Top: the eight \method\ samples of one patch are averaged and read once, and the canopy is lost. Bottom: the model reads each sample and the predictions are averaged, which recovers the canopy. Right: the target.}\label{fig:readout}
\end{figure}

This section reports the per-architecture readout-order scores, image fidelity metrics and utility gap of the main paper. \Cref{tab:mkpk} gives the per-architecture scores behind the $K=8$ rows of Table~5 of the main paper, and \cref{fig:readout} shows why the readout order matters for a nonlinear canopy height model.

\begin{table*}[t]
\centering
\caption{Readout order with eight samples per patch, all test patches, as B5 / U / S. mK: prediction on the mean sample. pK: mean of the eight predictions. Canopy height: RMSE in m, and its reduction in the last column.}\label{tab:mkpk}
\small
\setlength{\tabcolsep}{8pt}
\begin{tabular}{lccc}
\toprule
Task & mK & pK & pK $-$ mK \\
\midrule
Road AP & 0.179 / 0.130 / 0.117 & 0.355 / 0.398 / 0.372 & +0.176 / +0.268 / +0.255 \\
Dam F1 & 0.487 / 0.356 / 0.631 & 0.477 / 0.394 / 0.654 & $-$0.010 / +0.038 / +0.023 \\
Urban LC mIoU & 0.335 / 0.310 / 0.320 & 0.381 / 0.382 / 0.386 & +0.046 / +0.072 / +0.067 \\
Canopy height (m) & 8.34 / 8.58 / 8.15 & 4.38 / 4.55 / 4.74 & +3.96 / +4.03 / +3.41 \\
Chesa.\ LC mIoU & 0.440 / 0.377 / 0.403 & 0.466 / 0.450 / 0.470 & +0.025 / +0.073 / +0.066 \\
\bottomrule
\end{tabular}
\end{table*}

We report image fidelity on all test patches with one sample per patch as peak signal-to-noise ratio (PSNR) / structural similarity (SSIM) / learned perceptual image patch similarity (LPIPS-VGG). PSNR uses the four bands clipped to $[0,1]$ with a data range of 1, SSIM is the band mean of single-band SSIM and LPIPS-VGG reads B4, B3 and B2 clipped to $[0,0.3]$. Each value is the mean over the test patches of a task, averaged over the five tasks with the two canopy height sources pooled. The resulting triplets are bicubic 32.44 / 0.852 / 0.432, Deep-Harm.\ 33.29 / 0.876 / 0.417, TTST 33.66 / 0.889 / 0.378, HAT-S 33.89 / 0.895 / 0.355, SEN2SR 33.83 / 0.894 / 0.362, ESC 33.59 / 0.886 / 0.378, RRDB+GAN 31.63 / 0.846 / 0.341, OFTSR 32.90 / 0.865 / 0.350, DDNM 31.52 / 0.828 / 0.402, PMRF 32.44 / 0.846 / 0.371, HAT + \method\ 32.06 / 0.840 / 0.343, HAT + \method\ with 24 Euler steps 31.85 / 0.832 / 0.348, SEN2SR + \method\ 31.69 / 0.832 / 0.353 and ESC + \method\ 31.75 / 0.828 / 0.363.

The utility gap of Figure~1(b) of the main paper is
\begin{equation}
G(F)=\frac1{15}\sum_{j=1}^{15}\frac{q_j(\mathrm{S2})-q_j(F)}{q_j(\mathrm{S2})-q_j(\mathrm{bicubic})},
\end{equation}
where $q_j$ is the score of frozen model $j$ in Table~2 of the main paper, so $G=0$ for real Sentinel-2 and $G=1$ for bicubic interpolation. The same expression holds for RMSE because its numerator and denominator change sign together. From the scores of Table~2 of the main paper, $G$ is 0.266 for HAT + \method, 0.303 for ESC + \method, 0.328 for SEN2SR + \method, 0.457 for PMRF, 0.471 for DDNM, 0.560 for OFTSR, 0.665 for RRDB+GAN, 0.785 for HAT-S, 0.833 for ESC, 0.843 for SEN2SR, 0.938 for TTST and 0.976 for Deep-Harm.

\section{Public models}\label{sec:spublic}

This section gives the sources of the four public models in Section~5.2 of the main paper and describes how we run them. Each model keeps its released weights, band order, input scaling and decision rule, and all SR models share the same patches and readout. \Cref{tab:counts} summarizes the number of frozen and public models on which each \method\ variant scores better.

\begin{table}[!ht]
\centering
\caption{Number of models on which each \method\ variant scores better, taken from Tables~2 and~4 of the main paper. Own backbone compares each variant with its own regression backbone alone, and Best existing compares it with the best non-\method\ method for each model.}\label{tab:counts}
\small
\setlength{\tabcolsep}{3pt}
\begin{tabular}{@{}lcccc@{}}
\toprule
 & \multicolumn{2}{c}{Own backbone} & \multicolumn{2}{c}{Best existing} \\
\cmidrule(lr){2-3}\cmidrule(lr){4-5}
Variant & Frozen & Public & Frozen & Public \\
\midrule
HAT + \method & 14 / 15 & 4 / 4 & 14 / 15 & 3 / 4 \\
SEN2SR + \method & 14 / 15 & 4 / 4 & 13 / 15 & 3 / 4 \\
ESC + \method & 14 / 15 & 4 / 4 & 14 / 15 & 2 / 4 \\
\bottomrule
\end{tabular}
\end{table}

An \method\ variant provides the best input for every public model, namely HAT + \method\ for canopy height and FTW fields and SEN2SR + \method\ for DA fields and surface water. In the first column of \cref{tab:counts}, every frozen-model exception is the SegFormer-B5 dam model.

\paragraph{Canopy height.} We use the released ensemble of Lang \etal~\cite{Lang2023CanopyHeight}. It reads 12 Sentinel-2 bands, so the SR models replace B2, B3, B4 and B8 and the other bands come from the real Sentinel-2 scene for every row. The model was trained on lidar heights that differ from our NAIP labels. We therefore score the RMSE between its prediction on an SR input and its prediction on all real Sentinel-2 bands over the canopy height test patches. The real Sentinel-2 row of Table~4 of the main paper differs from this reference only in the four 10\,m bands, which come from our paired patch.

\paragraph{Field boundaries.} We use the released Fields of The World (FTW) model~\cite{Kerner2025FTW} and Delineate Anything~\cite{Lavreniuk2025DelineateAnything} with their default settings. Both are scored by field IoU on test chips and labels of the FTW benchmark, for which we retrieve the Landsat images.{} The FTW model reads two dates, and each SR model converts the Landsat image of each date separately. The real Sentinel-2 row reads the released chips.

\paragraph{Surface water.} We use OmniWaterMask~\cite{Wright2025OmniWaterMask} and evaluate the water mask produced by its network using the default decision rule and without the optional vector hints. Surface water IoU is pooled over the test patches with water labels, namely the water class of the Chesa.\ LC and Urban LC patches and the dam labels of the Dam patches.

\FloatBarrier
\section{Super-resolved images}\label{sec:simg}

\begin{figure*}[t]
\centering
\includegraphics[width=\textwidth]{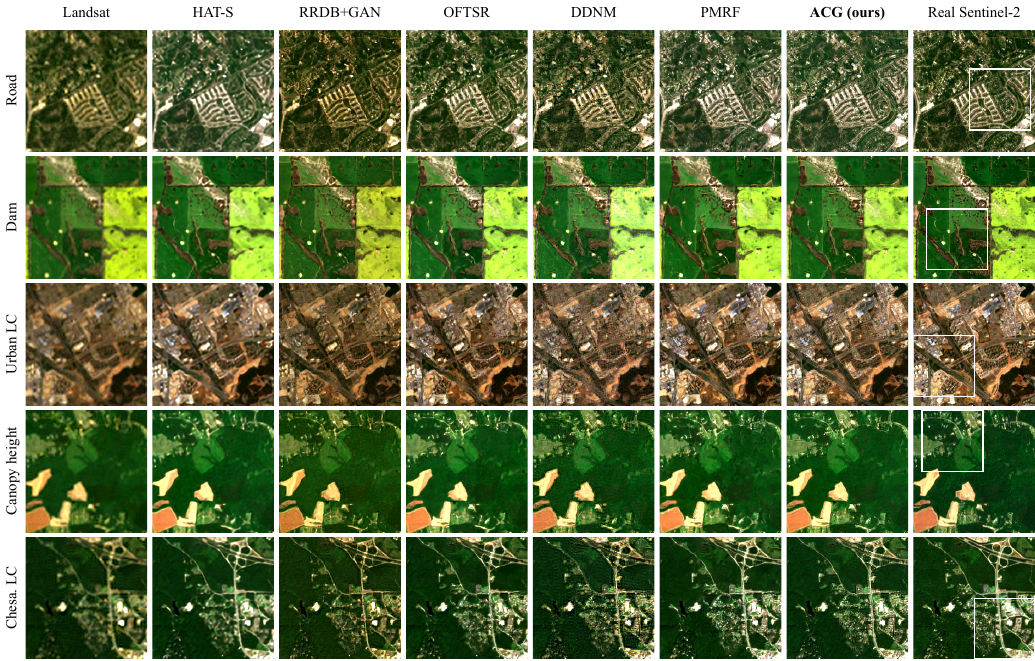}
\caption{Super-resolved images in true color. One sample per patch for each generator. Bands B4, B3 and B2 share one linear stretch per row, set from the 2nd to 98th percentile of the real Sentinel-2 window. Rows show 2.24\,km windows at the test locations of Figure~4 of the main paper, one per task, whereas the dam panel of Figure~4 shows a tighter crop. Columns show the Landsat input interpolated to 10\,m, the outputs of six methods and the paired real Sentinel-2 image. The white box marks the crop of \cref{fig:visnir}.}\label{fig:visrgb}
\end{figure*}

\begin{figure*}[t]
\centering
\includegraphics[width=\textwidth]{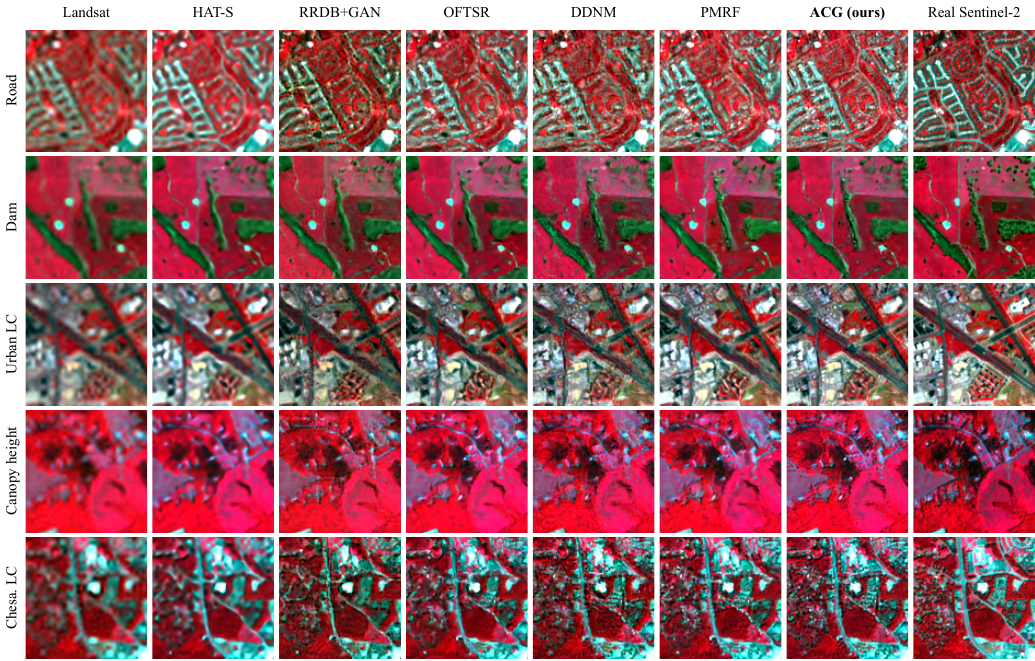}
\caption{Super-resolved images in false color, enlarged. One sample per patch for each generator. Bands B8, B4 and B3 each use one linear stretch per row, set from the 2nd to 98th percentile of the real Sentinel-2 window. Rows show a 1.12\,km crop of each window of \cref{fig:visrgb}, and columns are as in \cref{fig:visrgb}.}\label{fig:visnir}
\end{figure*}

This section displays the super-resolved images that the frozen models read. \Cref{fig:visrgb,fig:visnir} show these outputs on the test windows of Figure~4 of the main paper.

%% file: main.bbl
\begin{thebibliography}{66}
\providecommand{\natexlab}[1]{#1}
\providecommand{\url}[1]{\texttt{#1}}
\expandafter\ifx\csname urlstyle\endcsname\relax
  \providecommand{\doi}[1]{doi: #1}\else
  \providecommand{\doi}{doi: \begingroup \urlstyle{rm}\Url}\fi

\bibitem[Al-Emadi et~al.(2025)Al-Emadi, Yang, and Ofli]{SatelliteShift}
Sara~A. Al-Emadi, Yin Yang, and Ferda Ofli.
\newblock Benchmarking object detectors under real-world distribution shifts in
  satellite imagery.
\newblock In \emph{Proceedings of the IEEE/CVF Conference on Computer Vision
  and Pattern Recognition (CVPR)}, pages 8299--8309, 2025.

\bibitem[Astruc et~al.(2025)Astruc, Gonthier, Mallet, and Landrieu]{AnySat}
Guillaume Astruc, Nicolas Gonthier, Cl\'ement Mallet, and Loic Landrieu.
\newblock {AnySat}: One {Earth} observation model for many resolutions, scales,
  and modalities.
\newblock In \emph{Proceedings of the IEEE/CVF Conference on Computer Vision
  and Pattern Recognition (CVPR)}, pages 19530--19540, 2025.

\bibitem[Aybar et~al.(2026)Aybar, Contreras, Donike, Portalés-Julià,
  Mateo-García, and Gómez-Chova]{SEN2SR2026}
Cesar Aybar, Julio Contreras, Simon Donike, Enrique Portalés-Julià, Gonzalo
  Mateo-García, and Luis Gómez-Chova.
\newblock A radiometrically and spatially consistent super-resolution framework
  for {Sentinel-2}.
\newblock \emph{Remote Sensing of Environment}, 334:\penalty0 115222, 2026.

\bibitem[Bahat and Michaeli(2020)]{ExplorableSR}
Yuval Bahat and Tomer Michaeli.
\newblock Explorable super resolution.
\newblock In \emph{Proceedings of the IEEE/CVF Conference on Computer Vision
  and Pattern Recognition (CVPR)}, pages 2716--2725, 2020.

\bibitem[Blau and Michaeli(2018)]{NEW_Blau2018PD}
Yochai Blau and Tomer Michaeli.
\newblock The perception-distortion tradeoff.
\newblock In \emph{Proceedings of the IEEE Conference on Computer Vision and
  Pattern Recognition (CVPR)}, pages 6228--6237, 2018.

\bibitem[Brown et~al.(2022)Brown, Brumby, Guzder-Williams, Birch, Hyde,
  Mazzariello, Czerwinski, Pasquarella, Haertel, Ilyushchenko, Schwehr, Weisse,
  Stolle, Hanson, Guinan, Moore, and Tait]{Brown2022DynamicWorld}
Christopher~F. Brown, Steven~P. Brumby, Brookie Guzder-Williams, Tanya Birch,
  Samantha~Brooks Hyde, Joseph Mazzariello, Wanda Czerwinski, Valerie~J.
  Pasquarella, Robert Haertel, Simon Ilyushchenko, Kurt Schwehr, Mikaela
  Weisse, Fred Stolle, Craig Hanson, Oliver Guinan, Rebecca Moore, and
  Alexander~M. Tait.
\newblock {Dynamic World}, near real-time global 10 m land use land cover
  mapping.
\newblock \emph{Scientific Data}, 9:\penalty0 251, 2022.

\bibitem[Cao et~al.(2026)Cao, He, Li, Zhu, Wang, Ma, Zhang, Zhou, Xie, and
  Zhang]{PanScale}
Ke Cao, Xuanhua He, Xueheng Li, Lingting Zhu, Yingying Wang, Ao Ma, Zhanjie
  Zhang, Man Zhou, Chengjun Xie, and Jie Zhang.
\newblock Cross-scale pansharpening via {ScaleFormer} and the {PanScale}
  benchmark.
\newblock In \emph{Proceedings of the IEEE/CVF Conference on Computer Vision
  and Pattern Recognition (CVPR)}, pages 13211--13221, 2026.

\bibitem[Chen and Davies(2020)]{Chen2020DeepDecomposition}
Dongdong Chen and Mike~E. Davies.
\newblock Deep decomposition learning for inverse imaging problems.
\newblock In \emph{European Conference on Computer Vision (ECCV)}, pages
  510--526, 2020.

\bibitem[Chen et~al.(2025)Chen, Chen, Liu, Chiang, Kuo, and Yang]{UniRestore}
I-Hsiang Chen, Wei-Ting Chen, Yu-Wei Liu, Yuan-Chun Chiang, Sy-Yen Kuo, and
  Ming-Hsuan Yang.
\newblock {UniRestore}: Unified perceptual and task-oriented image restoration
  model using diffusion prior.
\newblock In \emph{Proceedings of the IEEE/CVF Conference on Computer Vision
  and Pattern Recognition (CVPR)}, pages 17969--17979, 2025.

\bibitem[Chen et~al.(2023)Chen, Wang, Zhou, Qiao, and Dong]{HAT}
Xiangyu Chen, Xintao Wang, Jiantao Zhou, Yu Qiao, and Chao Dong.
\newblock Activating more pixels in image super-resolution transformer.
\newblock In \emph{Proceedings of the IEEE/CVF Conference on Computer Vision
  and Pattern Recognition (CVPR)}, pages 22367--22377, 2023.

\bibitem[Chung et~al.(2023)Chung, Kim, McCann, Klasky, and
  Ye]{NEW_Chung2023DPS}
Hyungjin Chung, Jeongsol Kim, Michael~T. McCann, Marc~L. Klasky, and Jong~Chul
  Ye.
\newblock Diffusion posterior sampling for general noisy inverse problems.
\newblock In \emph{International Conference on Learning Representations
  (ICLR)}, 2023.

\bibitem[Claverie et~al.(2018)Claverie, Ju, Masek, Dungan, Vermote, Roger,
  Skakun, and Justice]{NEW_Claverie2018HLS}
Martin Claverie, Junchang Ju, Jeffrey~G. Masek, Jennifer~L. Dungan, Eric~F.
  Vermote, Jean-Claude Roger, Sergii~V. Skakun, and Christopher Justice.
\newblock The {Harmonized Landsat and Sentinel-2} surface reflectance data set.
\newblock \emph{Remote Sensing of Environment}, 219:\penalty0 145--161, 2018.

\bibitem[Cornebise et~al.(2022)Cornebise, Or{\v{s}}oli{\'c}, and
  Kalaitzis]{NEW_Cornebise2022WorldStrat}
Julien Cornebise, Ivan Or{\v{s}}oli{\'c}, and Freddie Kalaitzis.
\newblock Open high-resolution satellite imagery: The {WorldStrat} dataset --
  with application to super-resolution.
\newblock In \emph{Advances in Neural Information Processing Systems (Datasets
  and Benchmarks Track)}, pages 25979--25991, 2022.

\bibitem[Dai et~al.(2016)Dai, Wang, Chen, and Van~Gool]{NEW_Dai2016SRHelpful}
Dengxin Dai, Yujian Wang, Yuhua Chen, and Luc Van~Gool.
\newblock Is image super-resolution helpful for other vision tasks?
\newblock In \emph{2016 IEEE Winter Conference on Applications of Computer
  Vision (WACV)}, pages 1--9, 2016.

\bibitem[{Department of Energy, Environment and Climate
  Action}(2019)]{VicFarmDams}
{Department of Energy, Environment and Climate Action}.
\newblock {Farm Dam Boundaries}.
\newblock Victorian Government data directory, 2019.

\bibitem[{Department of Primary Industries and Regional
  Development}(2022)]{DPIRD083FarmDams}
{Department of Primary Industries and Regional Development}.
\newblock Farm dams of {Western Australia} ({DPIRD-083}).
\newblock Government of Western Australia data catalogue, 2022.

\bibitem[Fogel et~al.(2025)Fogel, Perron, Besic, Saint-Andr\'e,
  Pellissier-Tanon, Schwartz, Boudras, Fayad, d'Aspremont, Landrieu, and
  Ciais]{OpenCanopy}
Fajwel Fogel, Yohann Perron, Nikola Besic, Laurent Saint-Andr\'e, Agn\`es
  Pellissier-Tanon, Martin Schwartz, Thomas Boudras, Ibrahim Fayad, Alexandre
  d'Aspremont, Loic Landrieu, and Philippe Ciais.
\newblock {Open-Canopy}: Towards very high resolution forest monitoring.
\newblock In \emph{Proceedings of the IEEE/CVF Conference on Computer Vision
  and Pattern Recognition (CVPR)}, pages 1395--1406, 2025.

\bibitem[Freirich et~al.(2021)Freirich, Michaeli, and
  Meir]{NEW_Freirich2021DPWasserstein}
Dror Freirich, Tomer Michaeli, and Ron Meir.
\newblock A theory of the distortion-perception tradeoff in {Wasserstein}
  space.
\newblock In \emph{Advances in Neural Information Processing Systems}, pages
  25661--25672, 2021.

\bibitem[Gualdr\'on-Hurtado et~al.(2026)Gualdr\'on-Hurtado, Jacome, Su\'arez,
  and Arguello]{GSNR}
Romario Gualdr\'on-Hurtado, Roman Jacome, Rafael~S. Su\'arez, and Henry
  Arguello.
\newblock {GSNR}: Graph smooth null-space representation for inverse problems.
\newblock In \emph{Proceedings of the IEEE/CVF Conference on Computer Vision
  and Pattern Recognition (CVPR)}, pages 12469--12479, 2026.

\bibitem[Han et~al.(2024)Han, Zhang, Shi, and Reichstein]{MultiSensor}
Boran Han, Shuai Zhang, Xingjian Shi, and Markus Reichstein.
\newblock Bridging remote sensors with multisensor geospatial foundation
  models.
\newblock In \emph{Proceedings of the IEEE/CVF Conference on Computer Vision
  and Pattern Recognition (CVPR)}, pages 27852--27862, 2024.

\bibitem[Haris et~al.(2021)Haris, Shakhnarovich, and
  Ukita]{NEW_Haris2021TaskDrivenSR}
Muhammad Haris, Greg Shakhnarovich, and Norimichi Ukita.
\newblock Task-driven super resolution: Object detection in low-resolution
  images.
\newblock In \emph{Neural Information Processing (ICONIP 2021), Communications
  in Computer and Information Science}, pages 387--395, 2021.

\bibitem[Herzog et~al.(2026)Herzog, Bastani, Zhang, Tseng, Redmon, Sablon,
  Park, Morrison, Buraczynski, Farley, Hansen, Howe, Johnson, Otterlee,
  Schmitt, Pitelka, Daspit, Ratner, Wilhelm, Wood, Jacobi, Kerner, Shelhamer,
  Farhadi, Krishna, and Beukema]{OlmoEarth}
Henry Herzog, Favyen Bastani, Yawen Zhang, Gabriel Tseng, Joseph Redmon,
  Hadrien Sablon, Ryan Park, Jacob Morrison, Alexandra Buraczynski, Karen
  Farley, Josh Hansen, Andrew Howe, Patrick~Alan Johnson, Mark Otterlee, Ted
  Schmitt, Hunter Pitelka, Stephen Daspit, Rachel Ratner, Christopher Wilhelm,
  Sebastian Wood, Mike Jacobi, Hannah Kerner, Evan Shelhamer, Ali Farhadi,
  Ranjay Krishna, and Patrick Beukema.
\newblock {OlmoEarth}: Stable latent image modeling for multimodal {Earth}
  observation.
\newblock In \emph{Proceedings of the IEEE/CVF Conference on Computer Vision
  and Pattern Recognition (CVPR)}, pages 34806--34817, 2026.

\bibitem[Kawar et~al.(2022)Kawar, Elad, Ermon, and Song]{NEW_Kawar2022DDRM}
Bahjat Kawar, Michael Elad, Stefano Ermon, and Jiaming Song.
\newblock Denoising diffusion restoration models.
\newblock In \emph{Advances in Neural Information Processing Systems}, pages
  23593--23606, 2022.

\bibitem[Kerner et~al.(2025)Kerner, Chaudhari, Ghosh, Robinson, Ahmad, Choi,
  Jacobs, Holmes, Mohr, Dodhia, Lavista~Ferres, and Marcus]{Kerner2025FTW}
Hannah Kerner, Snehal Chaudhari, Aninda Ghosh, Caleb Robinson, Adeel Ahmad,
  Eddie Choi, Nathan Jacobs, Chris Holmes, Matthias Mohr, Rahul Dodhia, Juan~M.
  Lavista~Ferres, and Jennifer Marcus.
\newblock {Fields of The World}: A machine learning benchmark dataset for
  global agricultural field boundary segmentation.
\newblock In \emph{AAAI Conference on Artificial Intelligence}, pages
  28151--28159, 2025.

\bibitem[Kim et~al.(2024)Kim, Oh, and Lee]{SR4IR}
Jaeha Kim, Junghun Oh, and Kyoung~Mu Lee.
\newblock Beyond image super-resolution for image recognition with task-driven
  perceptual loss.
\newblock In \emph{Proceedings of the IEEE/CVF Conference on Computer Vision
  and Pattern Recognition (CVPR)}, pages 2651--2661, 2024.

\bibitem[Kim et~al.(2025)Kim, Oh, and Lee]{Kim2025EDTR}
Jaeha Kim, Junghun Oh, and Kyoung~Mu Lee.
\newblock Exploiting diffusion prior for task-driven image restoration.
\newblock In \emph{Proceedings of the IEEE/CVF International Conference on
  Computer Vision (ICCV)}, pages 10151--10161, 2025.

\bibitem[Lanaras et~al.(2018)Lanaras, Bioucas-Dias, Galliani, Baltsavias, and
  Schindler]{NEW_Lanaras2018DSen2}
Charis Lanaras, Jos{\'e} Bioucas-Dias, Silvano Galliani, Emmanuel Baltsavias,
  and Konrad Schindler.
\newblock Super-resolution of {Sentinel-2} images: Learning a globally
  applicable deep neural network.
\newblock \emph{ISPRS Journal of Photogrammetry and Remote Sensing},
  146:\penalty0 305--319, 2018.

\bibitem[Lang et~al.(2023)Lang, Jetz, Schindler, and
  Wegner]{Lang2023CanopyHeight}
Nico Lang, Walter Jetz, Konrad Schindler, and Jan~Dirk Wegner.
\newblock A high-resolution canopy height model of the {Earth}.
\newblock \emph{Nature Ecology \& Evolution}, 7\penalty0 (11):\penalty0
  1778--1789, 2023.

\bibitem[Lavreniuk et~al.(2025)Lavreniuk, Kussul, Shelestov, Yailymov, Salii,
  Kuzin, and Szantoi]{Lavreniuk2025DelineateAnything}
Mykola Lavreniuk, Nataliia Kussul, Andrii Shelestov, Bohdan Yailymov, Yevhenii
  Salii, Volodymyr Kuzin, and Zoltan Szantoi.
\newblock {Delineate Anything}: Resolution-agnostic field boundary delineation
  on satellite imagery.
\newblock In \emph{European Conference on Artificial Intelligence (ECAI)},
  2025.

\bibitem[Lee et~al.(2025)Lee, Yun, and Ro]{ESC2025}
Dongheon Lee, Seokju Yun, and Youngmin Ro.
\newblock Emulating self-attention with convolution for efficient image
  super-resolution.
\newblock In \emph{Proceedings of the IEEE/CVF International Conference on
  Computer Vision (ICCV)}, pages 24467--24477, 2025.

\bibitem[Li et~al.(2025)Li, Liu, Cao, Bai, Zhou, Meng, and Wang]{SegEarthOV}
Kaiyu Li, Ruixun Liu, Xiangyong Cao, Xueru Bai, Feng Zhou, Deyu Meng, and Zhi
  Wang.
\newblock {SegEarth-OV}: Towards training-free open-vocabulary segmentation for
  remote sensing images.
\newblock In \emph{Proceedings of the IEEE/CVF Conference on Computer Vision
  and Pattern Recognition (CVPR)}, pages 10545--10556, 2025.

\bibitem[Li et~al.(2026)Li, Chai, Wang, Jia, Li, Mai, Skakun, Manocha, and
  Xie]{Li2026GeoSRBench}
Zhili Li, Kangyang Chai, Zhihao Wang, Xiaowei Jia, Yanhua Li, Gengchen Mai,
  Sergii Skakun, Dinesh Manocha, and Yiqun Xie.
\newblock Beyond visual fidelity: Benchmarking super-resolution models for
  large-scale remote sensing imagery via downstream task integration.
\newblock \emph{arXiv preprint arXiv:2605.00310}, 2026.

\bibitem[Lipman et~al.(2023)Lipman, Chen, Ben-Hamu, Nickel, and
  Le]{NEW_Lipman2023FlowMatching}
Yaron Lipman, Ricky T.~Q. Chen, Heli Ben-Hamu, Maximilian Nickel, and Matt Le.
\newblock Flow matching for generative modeling.
\newblock In \emph{International Conference on Learning Representations
  (ICLR)}, 2023.

\bibitem[Liu et~al.(2023)Liu, Gong, and Liu]{RectifiedFlow2023}
Xingchao Liu, Chengyue Gong, and Qiang Liu.
\newblock Flow straight and fast: Learning to generate and transfer data with
  rectified flow.
\newblock In \emph{International Conference on Learning Representations}, 2023.

\bibitem[Liu et~al.(2021)Liu, Lin, Cao, Hu, Wei, Zhang, Lin, and Guo]{Swin2021}
Ze Liu, Yutong Lin, Yue Cao, Han Hu, Yixuan Wei, Zheng Zhang, Stephen Lin, and
  Baining Guo.
\newblock {Swin Transformer}: Hierarchical vision transformer using shifted
  windows.
\newblock In \emph{Proceedings of the IEEE/CVF International Conference on
  Computer Vision (ICCV)}, pages 10012--10022, 2021.

\bibitem[Michel et~al.(2025)Michel, Kalinicheva, and Inglada]{Michel2024}
Julien Michel, Ekaterina Kalinicheva, and Jordi Inglada.
\newblock Revisiting remote sensing cross-sensor single image super-resolution:
  The overlooked impact of geometric and radiometric distortion.
\newblock \emph{IEEE Transactions on Geoscience and Remote Sensing},
  63:\penalty0 1--22, 2025.

\bibitem[{Microsoft}(2021)]{MSRoadDetections}
{Microsoft}.
\newblock Road detections from {Microsoft Maps} aerial imagery.
\newblock GitHub repository microsoft/RoadDetections, 2021.

\bibitem[Morford et~al.(2026)Morford, Allred, Coons, Marcozzi, McCord, Smith,
  and Naugle]{NAIPCHM2026}
Scott~L. Morford, Brady~W. Allred, Shea~P. Coons, Anthony~A. Marcozzi, Sarah~E.
  McCord, Joseph~T. Smith, and David~E. Naugle.
\newblock A 0.6-meter resolution canopy height model for the contiguous {United
  States}.
\newblock \emph{Scientific Data}, 13:\penalty0 1207, 2026.

\bibitem[Ohayon et~al.(2025)Ohayon, Michaeli, and Elad]{PMRF2025}
Guy Ohayon, Tomer Michaeli, and Michael Elad.
\newblock Posterior-mean rectified flow: Towards minimum {MSE} photo-realistic
  image restoration.
\newblock In \emph{International Conference on Learning Representations}, 2025.

\bibitem[Pham et~al.(2026)Pham, Schug, Frantz, and van~der
  Linden]{Pham2026UrbanSR}
Vu-Dong Pham, Franz Schug, David Frantz, and Sebastian van~der Linden.
\newblock Mapping urban built-up types from 2000 to 2022 at 10-m resolution
  using super-resolution of {Landsat} spectral-temporal metrics and
  center-patch classification.
\newblock \emph{Remote Sensing of Environment}, 335:\penalty0 115251, 2026.

\bibitem[Saharia et~al.(2023)Saharia, Ho, Chan, Salimans, Fleet, and
  Norouzi]{NEW_Saharia2022SR3}
Chitwan Saharia, Jonathan Ho, William Chan, Tim Salimans, David~J. Fleet, and
  Mohammad Norouzi.
\newblock Image super-resolution via iterative refinement.
\newblock \emph{IEEE Transactions on Pattern Analysis and Machine
  Intelligence}, 45\penalty0 (4):\penalty0 4713--4726, 2023.

\bibitem[Sambandham et~al.(2024)Sambandham, Kirchheim, Ortmeier, and
  Mukhopadhaya]{DeepHarmonization2024}
Venkatesh~Thirugnana Sambandham, Konstantin Kirchheim, Frank Ortmeier, and
  Sayan Mukhopadhaya.
\newblock Deep learning-based harmonization and super-resolution of {Landsat-8}
  and {Sentinel-2} images.
\newblock \emph{ISPRS Journal of Photogrammetry and Remote Sensing},
  212:\penalty0 274--288, 2024.

\bibitem[Scheibenreif et~al.(2024)Scheibenreif, Mommert, and Borth]{GeoAdapt}
Linus Scheibenreif, Michael Mommert, and Damian Borth.
\newblock Parameter efficient self-supervised geospatial domain adaptation.
\newblock In \emph{Proceedings of the IEEE/CVF Conference on Computer Vision
  and Pattern Recognition (CVPR)}, pages 27841--27851, 2024.

\bibitem[Schwab et~al.(2019)Schwab, Antholzer, and
  Haltmeier]{NEW_Schwab2019NullSpace}
Johannes Schwab, Stephan Antholzer, and Markus Haltmeier.
\newblock Deep null space learning for inverse problems: Convergence analysis
  and rates.
\newblock \emph{Inverse Problems}, 35\penalty0 (2):\penalty0 025008, 2019.

\bibitem[Shi et~al.(2026)Shi, Chandler, Park, Shoushtari, and
  Kamilov]{NullFlow2026}
Xiao Shi, Edward~P. Chandler, Chicago~Y. Park, Shirin Shoushtari, and
  Ulugbek~S. Kamilov.
\newblock {NullFlow}: One-step generative reconstruction.
\newblock \emph{arXiv preprint arXiv:2606.22696}, 2026.

\bibitem[{U.S. Geological Survey}(2025)]{ChesapeakeLULC2024}
{U.S. Geological Survey}.
\newblock {Chesapeake Bay} land use/land cover ({LULC}) database, 2024 edition.
\newblock U.S. Geological Survey data release, 2025.

\bibitem[Van~Etten et~al.(2021)Van~Etten, Hogan, Manso, Shermeyer, Weir, and
  Lewis]{SpaceNet}
Adam Van~Etten, Daniel Hogan, Jesus~Martinez Manso, Jacob Shermeyer, Nicholas
  Weir, and Ryan Lewis.
\newblock The multi-temporal urban development {SpaceNet} dataset.
\newblock In \emph{Proceedings of the IEEE/CVF Conference on Computer Vision
  and Pattern Recognition (CVPR)}, pages 6398--6407, 2021.

\bibitem[Wan et~al.(2023)Wan, Baptista, Chen, Anderson, Boral, Sha, and
  Zepeda-N{\'u}{\~n}ez]{Wan2023DebiasCoarsely}
Zhong~Yi Wan, Ricardo Baptista, Yi-fan Chen, John~Roberts Anderson, Anudhyan
  Boral, Fei Sha, and Leonardo Zepeda-N{\'u}{\~n}ez.
\newblock Debias coarsely, sample conditionally: Statistical downscaling
  through optimal transport and probabilistic diffusion models.
\newblock In \emph{Advances in Neural Information Processing Systems
  (NeurIPS)}, pages 47749--47763, 2023.

\bibitem[Wang et~al.(2024)Wang, Yue, Zhou, Chan, and Loy]{NEW_Wang2024StableSR}
Jianyi Wang, Zongsheng Yue, Shangchen Zhou, Kelvin C.~K. Chan, and Chen~Change
  Loy.
\newblock Exploiting diffusion prior for real-world image super-resolution.
\newblock \emph{International Journal of Computer Vision}, 132\penalty0
  (12):\penalty0 5929--5949, 2024.

\bibitem[Wang et~al.(2026)Wang, Aksoy, and Sertel]{Wang2026Land2Sent}
Peijuan Wang, Samet Aksoy, and Elif Sertel.
\newblock A benchmark dataset for {Landsat}-to-{Sentinel} image generation
  using deep learning-driven super-resolution techniques.
\newblock \emph{Advances in Space Research}, 77:\penalty0 6855--6880, 2026.

\bibitem[Wang et~al.(2023{\natexlab{a}})Wang, Hu, Yu, and
  Zhang]{Wang2023GANNullSpace}
Yinhuai Wang, Yujie Hu, Jiwen Yu, and Jian Zhang.
\newblock {GAN} prior based null-space learning for consistent
  super-resolution.
\newblock In \emph{Proceedings of the AAAI Conference on Artificial
  Intelligence}, pages 2724--2732, 2023{\natexlab{a}}.

\bibitem[Wang et~al.(2023{\natexlab{b}})Wang, Yu, and Zhang]{DDNM2023}
Yinhuai Wang, Jiwen Yu, and Jian Zhang.
\newblock Zero-shot image restoration using denoising diffusion null-space
  model.
\newblock In \emph{International Conference on Learning Representations},
  2023{\natexlab{b}}.

\bibitem[Woo et~al.(2023)Woo, Debnath, Hu, Chen, Liu, Kweon, and
  Xie]{ConvNeXtV22023}
Sanghyun Woo, Shoubhik Debnath, Ronghang Hu, Xinlei Chen, Zhuang Liu, In~So
  Kweon, and Saining Xie.
\newblock {ConvNeXt V2}: Co-designing and scaling {ConvNets} with masked
  autoencoders.
\newblock In \emph{Proceedings of the IEEE/CVF Conference on Computer Vision
  and Pattern Recognition (CVPR)}, pages 16133--16142, 2023.

\bibitem[Wright et~al.(2025)Wright, Duncan, Callow, Thompson, and
  George]{Wright2025OmniWaterMask}
Nicholas Wright, John M.~A. Duncan, J.~Nik Callow, Sally~E. Thompson, and
  Richard~J. George.
\newblock Adaptive water body detection: Integrating deep learning, normalised
  difference water index, and vector data for farm dam water monitoring with
  {OmniWaterMask}.
\newblock \emph{ISPRS Journal of Photogrammetry and Remote Sensing},
  227:\penalty0 714--732, 2025.

\bibitem[Wu et~al.(2024)Wu, Yang, Sun, Zhang, Li, and Zhang]{SeeSR}
Rongyuan Wu, Tao Yang, Lingchen Sun, Zhengqiang Zhang, Shuai Li, and Lei Zhang.
\newblock {SeeSR}: Towards semantics-aware real-world image super-resolution.
\newblock In \emph{Proceedings of the IEEE/CVF Conference on Computer Vision
  and Pattern Recognition (CVPR)}, pages 25456--25467, 2024.

\bibitem[Xiao et~al.(2018)Xiao, Liu, Zhou, Jiang, and Sun]{UPerNet2018}
Tete Xiao, Yingcheng Liu, Bolei Zhou, Yuning Jiang, and Jian Sun.
\newblock Unified perceptual parsing for scene understanding.
\newblock In \emph{Proceedings of the European Conference on Computer Vision
  (ECCV)}, pages 418--434, 2018.

\bibitem[Xiao et~al.(2024)Xiao, Yuan, Jiang, He, Lin, and Zhang]{TTST2024}
Yi Xiao, Qiangqiang Yuan, Kui Jiang, Jiang He, Chia-Wen Lin, and Liangpei
  Zhang.
\newblock {TTST}: A top-k token selective transformer for remote sensing image
  super-resolution.
\newblock \emph{IEEE Transactions on Image Processing}, 33:\penalty0 738--752,
  2024.

\bibitem[Xie et~al.(2021)Xie, Wang, Yu, Anandkumar, Alvarez, and
  Luo]{SegFormer2021}
Enze Xie, Wenhai Wang, Zhiding Yu, Anima Anandkumar, Jose~M. Alvarez, and Ping
  Luo.
\newblock {SegFormer}: Simple and efficient design for semantic segmentation
  with transformers.
\newblock In \emph{Advances in Neural Information Processing Systems
  (NeurIPS)}, pages 12077--12090, 2021.

\bibitem[Yang et~al.(2023)Yang, Huang, Chang, Zhou, Yu, Zhang, and
  Zhao]{RecognitionIR}
Zizheng Yang, Jie Huang, Jiahao Chang, Man Zhou, Hu Yu, Jinghao Zhang, and Feng
  Zhao.
\newblock Visual recognition-driven image restoration for multiple degradation
  with intrinsic semantics recovery.
\newblock In \emph{Proceedings of the IEEE/CVF Conference on Computer Vision
  and Pattern Recognition (CVPR)}, pages 14059--14070, 2023.

\bibitem[Yin et~al.(2025)Yin, Li, Cao, Yao, Liu, Bai, Zhou, and
  Meng]{GlobalRoadGraph}
Pan Yin, Kaiyu Li, Xiangyong Cao, Jing Yao, Lei Liu, Xueru Bai, Feng Zhou, and
  Deyu Meng.
\newblock Towards satellite image road graph extraction: A global-scale dataset
  and a novel method.
\newblock In \emph{Proceedings of the IEEE/CVF Conference on Computer Vision
  and Pattern Recognition (CVPR)}, pages 1527--1537, 2025.

\bibitem[Yu et~al.(2024)Yu, Gu, Li, Hu, Kong, Wang, He, Qiao, and
  Dong]{NEW_Yu2024SUPIR}
Fanghua Yu, Jinjin Gu, Zheyuan Li, Jinfan Hu, Xiangtao Kong, Xintao Wang,
  Jingwen He, Yu Qiao, and Chao Dong.
\newblock Scaling up to excellence: Practicing model scaling for
  photo-realistic image restoration in the wild.
\newblock In \emph{Proceedings of the IEEE/CVF Conference on Computer Vision
  and Pattern Recognition (CVPR)}, pages 25669--25680, 2024.

\bibitem[Yue et~al.(2023)Yue, Wang, and Loy]{NEW_Yue2023ResShift}
Zongsheng Yue, Jianyi Wang, and Chen~Change Loy.
\newblock {ResShift}: Efficient diffusion model for image super-resolution by
  residual shifting.
\newblock In \emph{Advances in Neural Information Processing Systems}, pages
  13294--13307, 2023.

\bibitem[Zhang et~al.(2025)Zhang, Huang, and Li]{EcoVision2025}
Encheng Zhang, Xin Huang, and Jiayi Li.
\newblock {EcoVision}: Sub-meter land cover map over {China's} 42 major cities
  derived by an innovative artificial data annotation engine.
\newblock Zenodo, 2025.

\bibitem[Zhang et~al.(2026)Zhang, Zhao, Muhtar, Li, Zhang, and Xiao]{TexADiff}
Enzhuo Zhang, Sijie Zhao, Dilxat Muhtar, Zhenshi Li, Xueliang Zhang, and
  Pengfeng Xiao.
\newblock Remote sensing image super-resolution for imbalanced textures: A
  texture-aware diffusion framework.
\newblock In \emph{Proceedings of the IEEE/CVF Conference on Computer Vision
  and Pattern Recognition (CVPR)}, pages 38238--38247, 2026.

\bibitem[Zhang et~al.(2018)Zhang, Roy, Yan, Li, Huang, Vermote, Skakun, and
  Roger]{NEW_Zhang2018S2L8}
Hankui~K. Zhang, David~P. Roy, Lin Yan, Zhongbin Li, Haiyan Huang, Eric
  Vermote, Sergii Skakun, and Jean-Claude Roger.
\newblock Characterization of {Sentinel-2A} and {Landsat-8} top of atmosphere,
  surface, and nadir {BRDF} adjusted reflectance and {NDVI} differences.
\newblock \emph{Remote Sensing of Environment}, 215:\penalty0 482--494, 2018.

\bibitem[Zhu et~al.(2026)Zhu, Wang, Lu, Li, Yan, and Zhang]{OFTSR2026}
Yuanzhi Zhu, Ruiqing Wang, Shilin Lu, Junnan Li, Hanshu Yan, and Kai Zhang.
\newblock {OFTSR}: One-step flow for image super-resolution with tunable
  fidelity-realism trade-offs.
\newblock In \emph{International Conference on Learning Representations}, 2026.

\end{thebibliography}
